\documentclass[10pt,twocolumn,letterpaper]{article}

\usepackage[T1]{fontenc}
\ifdefined\XeTeXversion
  \catcode"2013=\active \def–{\textendash}
  \catcode"2019=\active \def’{\textquoteright}
\fi
\usepackage{booktabs}
\usepackage{multirow}
\usepackage{graphicx}
\usepackage{wrapfig}
\usepackage[table,dvipsnames]{xcolor}
\usepackage[pagenumbers]{cvpr}
\usepackage{algorithm}
\usepackage{algpseudocode}
\usepackage{amsmath,amssymb,graphicx,booktabs,multirow,microtype,array}
\newtheorem{observation}{Observation}

\newcommand{\ours}{VSD}

\definecolor{cvprblue}{rgb}{0.21,0.49,0.74}
\usepackage[pagebackref,breaklinks,colorlinks,allcolors=cvprblue]{hyperref}

\title{When Visual Signals Fade: Detecting Failures in Vision-Language-Action Models}

\author{
Xutao Wen$^{*}$, Qianyu Ye$^{*}$, Jingxi Lin, Kai Zhang, Weihao Zhao, Kunyang Lin$^{\dagger}$, Ping Luo$^{\dagger}$\\[3pt]
{\normalsize The University of Hong Kong \quad Tsinghua University}\\[2pt]
{\color{gray!65}\normalsize
$^{*}$Equal contribution \qquad $^{\dagger}$Corresponding authors}\\[2pt]
}

\begin{document}
\raggedbottom

\definecolor{fdoursblue}{RGB}{227,239,255}
\definecolor{fdtrainedgray}{gray}{0.55}

\providecommand{\fdbest}[1]{\textbf{#1}}
\providecommand{\fdsecond}[1]{\underline{#1}}
\providecommand{\fdgray}[1]{\textcolor{fdtrainedgray}{#1}}
\maketitle
\begin{abstract}
Vision-language-action (VLA) models demonstrate promising capabilities in robotic manipulation, but their actions can still lead to failures that are difficult to recover from. Timely failure detection in VLAs is therefore crucial for supporting prompt intervention and recovery. In this paper, we observe that failed executions tend to exhibit weaker visual signals and reduced directional alignment between visual-token updates and the architecture-specific overall attention update. Motivated by these observations, we propose a training-free diagnostic framework that detects failures by quantifying reductions in action-aligned visual signals. Specifically, we propose \textit{Visual Projection} (VP), which jointly captures visual signal strength and the directional alignment of visual-token updates with the overall update at action-query positions. We then introduce \textit{Visual Signal Deficit} (VSD), which measures standardized shortfalls in VP relative to successful references pooled across tasks for each policy--benchmark pair and aggregates them across execution steps into an episode-level failure score. Extensive experiments across multiple robotic benchmarks and VLA architectures demonstrate the effectiveness of our framework.
\end{abstract}

\section{Introduction}
\label{sec:intro}

Vision-language-action (VLA) policies connect visual observations and natural-language instructions to robot actions, enabling a single policy to perform a diverse set of embodied tasks \cite{kim2024openvla,kim2025fine,black2024pi_0,intelligence2025pi_0_5,bjorck2025gr00t}. Yet, successful task completion remains difficult to guarantee: an execution may drift gradually, fail only after many action chunks, or produce plausible actions that are inconsistent with the scene. Monitoring such systems therefore requires more than checking the final outcome; it calls for an internal signal that characterizes how the policy's action-generation process departs from successful behavior.

Recent work has begun to study runtime monitoring and failure prediction for generative robot policies and VLA systems \cite{farid2022failure,liu2024model,agia2024unpacking,romer2026failure,gu2026safe,park2026hide}. Existing approaches offer useful but incomplete signals. Distributional and uncertainty-based methods, including feature distances, nearest-neighbor scores, and representation-based statistics, can identify unusual observations or internal states \cite{lee2018simple,sun2022out,he2024rediffuser,liu2024multi,xu2025can,kuhn2023semantic,chen2024inside}; such signals can support failure detection, but novelty or uncertainty alone does not establish impending task failure. Moreover, these scores do not characterize how visual evidence contributes to action generation, a diagnostic question that motivates our work. Runtime consistency and progress monitors detect stalled or inconsistent behavior \cite{agia2024unpacking,sinha2024real,duan2024aha}, but typically observe external symptoms rather than the visual-to-action computation that may precede them. Learned failure predictors can exploit task-specific examples \cite{gu2026safe,park2026hide}, but require training data and may not generalize to failure modes absent from those data. These limitations motivate a direct question:

\begin{center}
\textit{Can we detect VLA failures by examining how visual evidence contributes to action generation?}
\end{center}

Answering this question presents two challenges. 1) \textit{Measuring visual contribution across architectures} is challenging: attention weights show how attention is allocated, but not the magnitude or direction of the resulting update to the action representation \cite{kobayashi2020attention}; moreover, VLA architectures route visual and action information through different pathways. 2) \textit{Turning an internal trace into a failure score} is non-trivial: successful executions naturally vary, while failure-related reductions may be intermittent; a detector must distinguish shortfalls from normal variation without fitting a separate failure classifier.

To tackle these challenges, we examine the visual signals involved in action generation and identify two recurring patterns in failed executions: weaker visual signals and reduced directional alignment between updates from visual tokens and the overall update from all tokens. These observations motivate \textbf{Visual Projection (VP)}, an architecture-aware measure that jointly captures visual signal strength and its alignment with action computation. Specifically, VP projects the update contributed by visual tokens onto the overall update direction at action-query positions. By accounting for both update magnitude and direction, VP characterizes how strongly visual information contributes along the direction in which the action representation is being updated, beyond what attention weights alone reveal. We instantiate this measure for $\pi_0$~\cite{black2024pi_0}, OpenVLA-OFT~\cite{kim2025fine}, and GR00T N1.7~\cite{bjorck2025gr00t}, adapting its construction to their distinct attention pathways. This offers a diagnostic perspective across flow-matching policies and deterministic action-chunk predictors.

Building on VP, we propose \textbf{Visual Signal Deficit (\ours{})}, a training-free framework for detecting failures from reductions in action-aligned visual signals. For each policy and benchmark, we construct a reference distribution by pooling VP values from successful executions across tasks. Robust location and scale estimates account for normal variation in successful behavior, allowing us to quantify unusually low VP values as standardized deficits. To capture both persistent degradation and recent changes, \ours{} combines cumulative deficit evidence with a local-window term, producing a score that can be updated as execution proceeds. We further use held-out successful trajectories to calibrate a time-dependent threshold through functional conformal calibration~\cite{angelopoulos2023conformal,diquigiovanni2021importance}, and flag a potential failure when the score first crosses this threshold. The resulting framework requires neither training an additional neural failure detector nor failure examples for reference construction and threshold calibration.

We evaluate \ours{} on RoboTwin~\cite{chen2025robotwin} and LIBERO-10~\cite{liu2023libero} using $\pi_0$, GR00T N1.7, and OpenVLA-OFT, and further assess $\pi_0$ and GR00T N1.7 on the heterogeneous tasks of VLA-Arena~\cite{zhang2025vla}. We also validate the framework with $\pi_{0.5}$~\cite{intelligence2025pi_0_5} on a real-world bimanual manipulation task. Across all eight evaluated simulation model--benchmark pairs, \ours{} achieves the highest balanced accuracy among the compared methods that do not train additional neural detectors, with gains of up to 14.6 percentage points over the strongest such baseline. On the real robot, it achieves 90.5\% balanced accuracy, outperforming the strongest evaluated baseline by 11.3 percentage points. Component ablations further show that visual signal strength and directional alignment provide complementary information: combining them improves average failure recall by 6.6 percentage points over the stronger individual component on RoboTwin and LIBERO-10. These results support visual contribution as an informative internal signal for VLA failure detection across architectures and execution settings. To summarize, our contributions are:
\begin{itemize}
    \item \textbf{A visual-contribution perspective on VLA failures.}
    We identify reduced visual signal strength and weaker alignment with the overall action-representation update as recurring characteristics of failed executions. We introduce Visual Projection (VP) to quantify both properties across distinct VLA attention architectures.

    \item \textbf{A training-free framework for online failure detection.}
    We propose Visual Signal Deficit (VSD), which measures robustly standardized VP deficits against successful references shared across tasks. By combining cumulative and recent deficits with time-dependent threshold calibration, \ours{} enables online failure detection without additional neural detector training or failure examples.

    \item \textbf{Extensive validation across policies and robotic settings.}
    Experiments span three simulation benchmarks and a real-world bimanual task. \ours{} achieves the highest balanced accuracy among methods without additional neural detector training in every evaluated simulation setting, while ablations confirm the complementary value of signal strength and directional alignment.
\end{itemize}

\section{Related Work}

\paragraph{Vision-language-action architectures and benchmarks.}
VLA policies extend generative visuomotor control \cite{chi2025diffusion} to language-conditioned action generation. They include autoregressive action-token models such as OpenVLA, parallel continuous-action variants such as OpenVLA-OFT, and flow-matching policies including $\pi_0$, $\pi_{0.5}$, and GR00T \cite{kim2024openvla,kim2025fine,black2024pi_0,intelligence2025pi_0_5,bjorck2025gr00t,lin2026egowild2dex,yang2026rise}. VLM4VLA further studies how vision-language backbones transfer to control \cite{zhang2026vlm4vla}, while benchmarks spanning long-horizon control, knowledge transfer, generalization, and sim-to-real evaluation support broad policy assessment \cite{mees2022calvin,liu2023libero,li2024evaluating,chen2025robotwin,chen2026robodojo,zhang2025vla,zhang2025vlabench,lin2023learning}.

\paragraph{Runtime failure detection.}
Existing approaches monitor different forms of evidence. OOD- and reference-based methods detect deviations in observations, latent states, or predicted dynamics \cite{farid2022failure,liu2024model,xu2025can,romer2026failure,zhou2026rc}; behavioral and VLM-based monitors assess action consistency or task progress \cite{agia2024unpacking,sinha2024real,duan2024aha}; and learned detectors map policy representations to failure scores \cite{gu2026safe,park2026hide}. Their alarms can be calibrated with conformal prediction \cite{angelopoulos2023conformal,diquigiovanni2021importance} and used to trigger verifier-based recovery, safety filtering, policy steering, test-time sampling, or self-improvement \cite{ali2025eve,seo2025uncertainty,yuan2026act,jang2026verifier,wang2026adarsi}. In contrast, VSD directly scores the policy's visual-to-action computation without training an additional failure predictor.

\paragraph{Internal uncertainty and visual contribution.}
Feature-distance and density scores measure representation novelty \cite{lee2018simple,sun2022out,he2024rediffuser,liu2024multi,xu2025can}, while sampling-based scores quantify output disagreement \cite{kuhn2023semantic,chen2024inside,romer2026failure}; neither directly characterizes visual contributions to actions. Transformer analyses describe information mixing through additive residual updates and show that token contributions depend on attention weights, value vectors, and output projections~\cite{elhage2021mathematical,kobayashi2020attention,mohebbi2023quantifying}. Multimodal and VLA studies analyze visual information flow, layer-wise sensitivity, and visual attribution to action predictions \cite{basu2024understanding,luo2026look,shi2026vla,zhang2026embodied}. VSI detects LVLM hallucinations using visual and textual residual contributions \cite{anonymous2026visual}. VP projects image-derived updates onto the overall VLA action-update direction. VSD then measures deficits in VP relative to successful executions and aggregates them over time.

\begin{figure}[t]
    \centering
    \includegraphics[width=\linewidth]{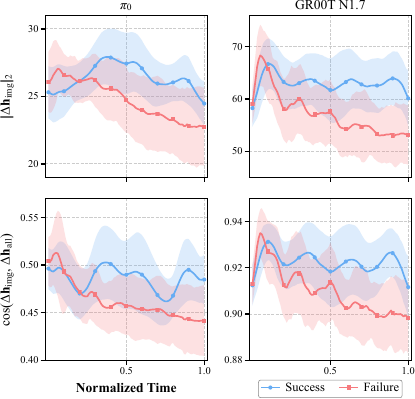}
    \vspace{-5mm}
    \caption{\textbf{Visual signal strength and directional alignment in successful and failed rollouts.} Failed rollouts tend to exhibit weaker visual signals and lower alignment with the overall update direction at action-query positions.}
    \label{fig:visual-contribution}
\end{figure}

\section{Motivation}
\label{sec:motivation}

We hypothesize that VLA failures are associated with weaker
visual signals and reduced alignment between visual-token
updates and the overall update during action generation.
To examine this hypothesis, we compare successful and failed
rollouts of $\pi_0$ and GR00T N1.7 on LIBERO-10.
Our analysis includes 502 successful and 98 failed trajectories
for $\pi_0$, and 526 successful and 74 failed trajectories
for GR00T N1.7. 
Figure~\ref{fig:visual-contribution} shows the mean and
standard deviation of visual signal strength and directional
alignment by outcome.

We examine two properties of visual information within
action generation. \emph{Visual signal strength} measures
the magnitude of the update contributed by visual tokens
to the action representation. \emph{Directional alignment}
measures the cosine similarity between this visual update
and the overall update at action-query positions,
indicating how closely their directions agree.
For GR00T N1.7, we use the sum of the image cross-attention
update and the subsequent state/action self-attention update
as the reference update.
The token-wise update decomposition, architecture-specific
constructions, and aggregation over action queries and
denoising steps are formally defined in
Sections~\ref{sec:token-wise-contributions}--~\ref{sec:vp}.
The resulting curves reveal two recurring observations.

\begin{observation}[Reduced visual signal strength]
\label{obs:visual-signal-strength}
Failed trajectories tend to exhibit weaker visual signals
at action-query positions than successful trajectories.
\end{observation}

The top row of Figure~\ref{fig:visual-contribution} shows
that failed rollouts generally have lower mean visual
signal strength in both models. Despite differences in
their architectures and absolute signal scales, the
separation between successful and failed executions
suggests that the strength of visual contributions
provides useful evidence for failure detection.

\begin{observation}[Weaker directional alignment]
\label{obs:directional-alignment}
Updates from visual tokens tend to be less aligned with
the overall update in failed trajectories than in
successful trajectories.
\end{observation}

The bottom row of Figure~\ref{fig:visual-contribution}
shows lower mean directional alignment for failed
rollouts in both models. This observation complements
the difference in signal strength: visual updates differ
in both magnitude and alignment with the overall action-representation update.

Together, these observations motivate
\textbf{Visual Projection (VP)}, which jointly captures
visual signal strength and directional alignment.
The variability across rollouts also indicates that
neither observation should be treated as a deterministic
signature of failure. We therefore introduce
\textbf{Visual Signal Deficit (VSD)} to measure
reductions in VP relative to robust successful-reference
statistics shared across tasks within each policy and
benchmark. By combining accumulated deficits with
recent deficit evidence, VSD turns these observations
into a signal for detecting execution failures.

\section{Method}
\label{sec:method}

\begin{figure*}[t]
\centering
\includegraphics[pagebox=cropbox,width=\textwidth]{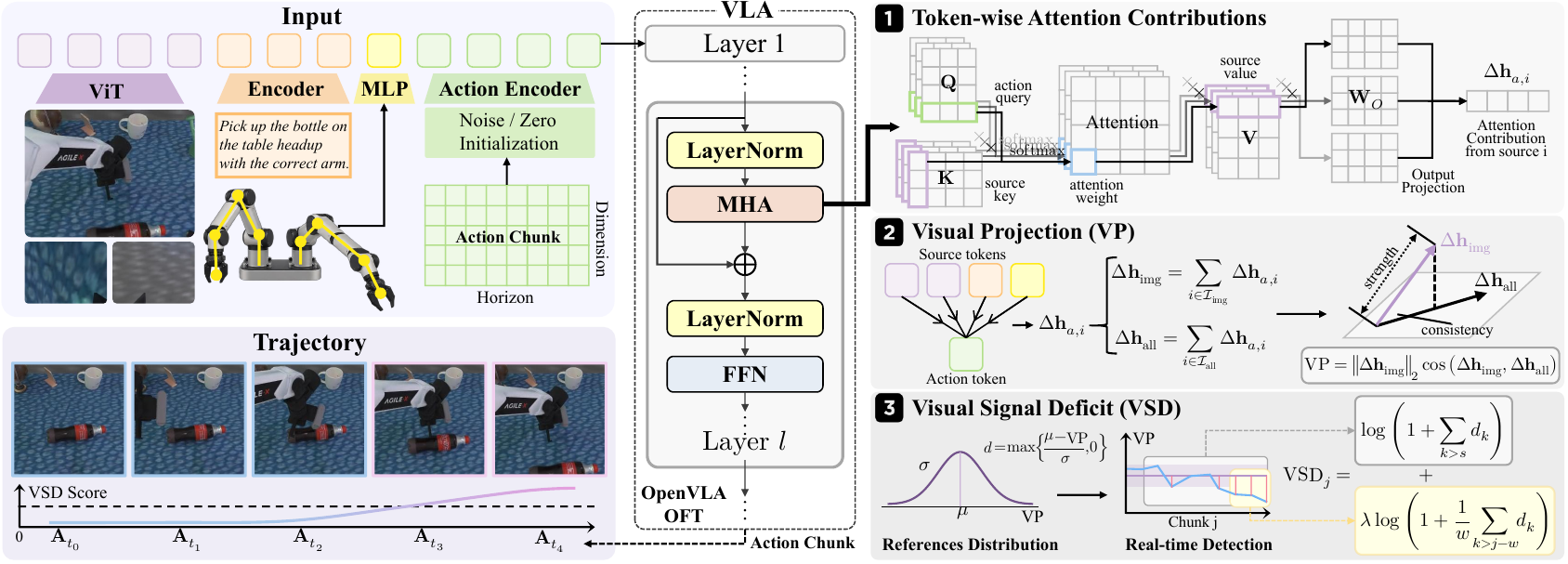}
\vspace{-5mm}
\caption{Overview of our framework. Visual Projection (VP) jointly measures visual signal strength and the directional alignment between visual-token updates and the overall update at action-query positions. Visual Signal Deficit (VSD) quantifies reductions in VP relative to successful references and combines cumulative and recent deficit evidence to detect VLA failures during execution.}
\label{fig:method-overview}
\vspace{-2mm}
\end{figure*}
\paragraph{Overview.}
Observations~\ref{obs:visual-signal-strength} and~\ref{obs:directional-alignment} suggest that failed executions are associated with weaker visual signals and reduced alignment between visual-token updates and the overall update. Motivated by these findings, we introduce \textbf{Visual Projection (VP)} (Section~\ref{sec:vp}), which jointly captures visual signal strength and directional alignment at action-query positions. VP builds on token-wise attention decomposition (Section~\ref{sec:token-wise-contributions}) and architecture-specific contribution aggregation (Section~\ref{sec:model-specific-aggregation}), providing a scalar measure of action-aligned visual contribution. We then introduce \textbf{Visual Signal Deficit (VSD)} (Section~\ref{sec:vsd}) to detect failures by identifying abnormally low VP values relative to successful executions. VSD robustly standardizes these shortfalls and combines cumulative and recent deficit evidence into an online monitoring score. A time-dependent threshold calibrated on held-out successful trajectories converts this score into failure alarms without training an additional neural detector. Figure~\ref{fig:method-overview} summarizes the resulting VP-to-VSD framework.

\subsection{Token-wise Attention Contributions}
\label{sec:token-wise-contributions}
At time step $t$, let $a$ denote an action query token and $i$
a source token. We use bold lowercase letters for row vectors
and superscript $h$ to index attention heads. For layer $l$
and head $h$, let
$\mathbf q_{t,a}^{l,h}\in\mathbb R^{1\times d_k}$,
$\mathbf k_{t,i}^{l,h}\in\mathbb R^{1\times d_k}$, and
$\mathbf v_{t,i}^{l,h}\in\mathbb R^{1\times d_v}$
denote the query, key, and value vectors used by the attention
operation, where $d_k$ and $d_v$ are the per-head key and value
dimensions, respectively. For each head, the attention weight from action token $a$ to
source token $i$ is
\begin{equation}
\alpha_{t,a,i}^{l,h}
=
\operatorname{softmax}_{i}
\left(
\frac{
\mathbf q_{t,a}^{l,h}
(\mathbf k_{t,i}^{l,h})^\top
}{\sqrt{d_k}}
\right),
\label{eq:attention-logit}
\end{equation}
where the softmax is evaluated over source positions accessible
to token $a$ under the model's attention mask \cite{vaswani2017attention}.
Each attention weight $\alpha_{t,a,i}^{l,h}\in[0,1]$ is a scalar and  is set to zero at masked positions.

Given these attention weights, the contribution of source
token $i$ to the attention output at action token $a$ is
\begin{equation}
\Delta\mathbf h_{t,a,i}^{l}
=
\sum_{h=1}^{H}
\alpha_{t,a,i}^{l,h}
\mathbf v_{t,i}^{l,h}
\mathbf W_O^{l,h},
\label{eq:token-wise-attention-decomposition}
\end{equation}
where $H$ is the number of query heads,
$\mathbf W_O^{l,h}\in\mathbb R^{d_v\times d_{\mathrm{out}}}$
is the block of the output projection corresponding to head
$h$, and
$\Delta\mathbf h_{t,a,i}^{l}\in
\mathbb R^{1\times d_{\mathrm{out}}}$.
Here, $d_{\mathrm{out}}$ is the hidden dimension of the action
query stream. Thus, each source-token contribution is obtained
by weighting its value vector, applying the corresponding
output-projection block, and summing over heads.
The output-projection bias, when present, is accounted for
separately. This decomposition describes the attention output
at inference time, before any subsequent residual gating or
feed-forward computation.

\subsection{Model-specific Contribution Aggregation}
\label{sec:model-specific-aggregation}

\paragraph{OpenVLA-OFT \cite{kim2025fine}.}
At each language-model layer $l$, image, text, and action tokens,
together with proprioceptive tokens when present, form a shared
token sequence. Let $\mathcal I_{\text{img}}$ denote the
image-token positions and $\mathcal I_{\text{all}}$ all source
positions in this sequence. For each action query $a$, we define
\begin{equation}
\Delta\mathbf h_{\text{img},t,a}^{l}
=
\sum_{i\in\mathcal I_{\text{img}}}
\Delta\mathbf h_{t,a,i}^{l},
\ 
\Delta\mathbf h_{\text{all},t,a}^{l}
=
\sum_{i\in\mathcal I_{\text{all}}}
\Delta\mathbf h_{t,a,i}^{l}.
\end{equation}
Contributions from inaccessible positions are zero under the
model's attention mask. Both aggregated updates are computed using the language model's attention weights, value representations, and output projection, before residual addition and feed-forward computation.

\begin{figure}[t]
\centering
\includegraphics[pagebox=cropbox,width=\columnwidth]{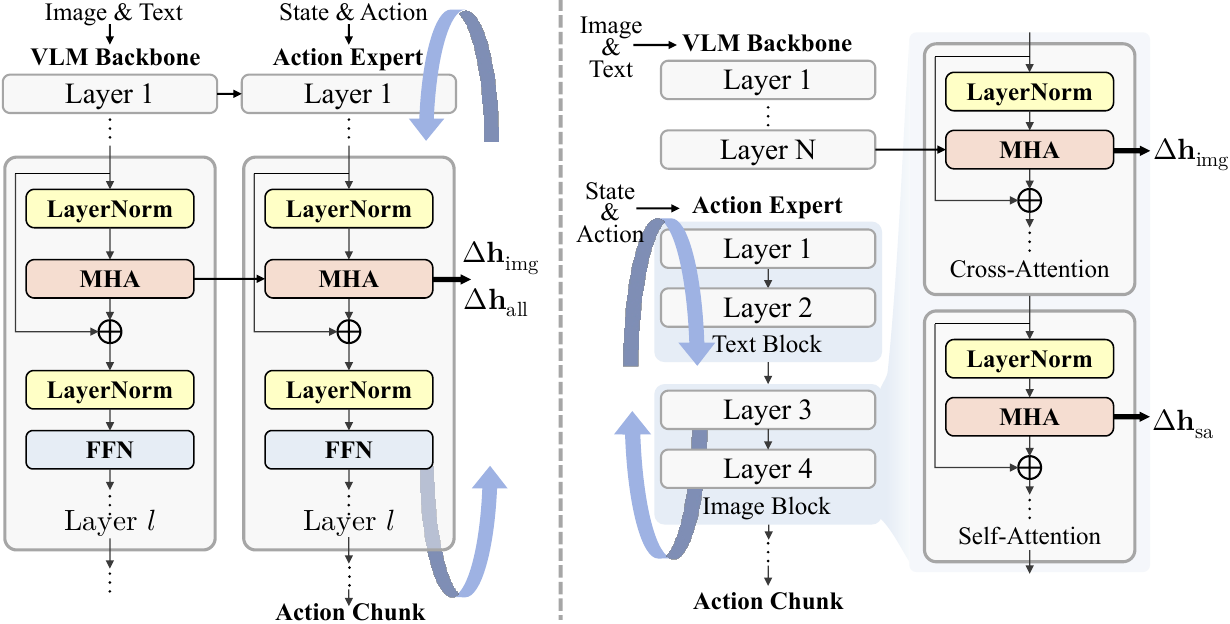}\par\smallskip
\vspace{-4mm}
\begin{subfigure}[t]{0.35\columnwidth}
\centering
\caption{$\pi_0$}
\label{fig:pi0}
\end{subfigure}\hfill
\begin{subfigure}[t]{0.5\columnwidth}
\centering
\caption{GR00T N1.7}
\label{fig:gr00t-n17}
\end{subfigure}
\vspace{-4mm}
\caption{Architecture-specific update paths for $\pi_0$ (left) and GR00T N1.7 (right). $\pi_0$ separates image/text prefix processing from action-expert processing; GR00T alternates image cross-attention and state/action self-attention blocks.}
\label{fig:pi0-gr00t}
\end{figure}

\paragraph{$\boldsymbol{\pi_0}$ and $\boldsymbol{\pi_{0.5}}$ \cite{black2024pi_0,intelligence2025pi_0_5}.}
As illustrated for $\pi_0$ in Figure~\ref{fig:pi0-gr00t}(a),
the vision-language backbone processes the image and text prefix,
while a separate action expert updates the action representations.
At each action-expert layer $l$, action queries attend to keys
and values from both the vision-language prefix and the
state/action suffix. This attention pathway allows us to isolate
the contribution from visual tokens and compare it with the
overall update received by each action query.
Let $\mathcal I_{\text{img}}$ denote the image-token positions
and let $\mathcal I_{\text{all}}$ denote all source-token positions in the prefix and suffix.
For each action query $a$, we define
\begin{equation}
\Delta\mathbf h_{\text{img},t,a}^{l}
=
\sum_{i\in\mathcal I_{\text{img}}}
\Delta\mathbf h_{t,a,i}^{l},
\ 
\Delta\mathbf h_{\text{all},t,a}^{l}
=
\sum_{i\in\mathcal I_{\text{all}}}
\Delta\mathbf h_{t,a,i}^{l}.
\end{equation}
Here, keys and values are produced by their respective source
streams, and each source-token contribution is mapped into the
action representation space through the action expert's output
projection, as defined in
Eq.~\ref{eq:token-wise-attention-decomposition}.
The two sums therefore express the visual contribution and the
overall attention update in the same space:
$\Delta\mathbf h_{\text{img},t,a}^{l}$ contains contributions
from image tokens only, whereas
$\Delta\mathbf h_{\text{all},t,a}^{l}$ includes all accessible
source tokens. Both updates are measured before residual
addition and feed-forward computation, providing the pair
used to compute VP in Section~\ref{sec:vp}.

\paragraph{GR00T \cite{bjorck2025gr00t}.}
As illustrated in Figure~\ref{fig:pi0-gr00t}(b), GR00T
introduces visual information through cross-attention and
mixes state/action representations through self-attention.
In a cross-attention block, action queries attend to encoder
features to incorporate visual information. The subsequent
self-attention block operates on the resulting state/action
representations, allowing the action update to reflect this
preceding visual conditioning. We therefore consider a pair
consisting of an image cross-attention layer $l$ and its
subsequent self-attention layer $l+1$.
Let $\mathcal I_{\text{img}}$ denote image
encoder positions and let
$\mathcal I_{\text{sa}}
=\mathcal I_{\text{state}}\cup\mathcal I_{\text{act}}$
denote the state/action source positions. For each action
query $a$, we define
\begin{equation}
\Delta\mathbf h_{\text{img},t,a}^{l}
=
\sum_{i\in\mathcal I_{\text{img}}}
\Delta\mathbf h_{t,a,i}^{l},
\ 
\Delta\mathbf h_{\text{sa},t,a}^{l}
=
\sum_{i\in\mathcal I_{\text{sa}}}
\Delta\mathbf h_{t,a,i}^{l+1}.
\end{equation}
Here, $l$ indexes the first layer of the block pair.
The first quantity captures the visual cross-attention
contribution, while the second captures the subsequent
state/action self-attention update.
We define the combined attention update as their sum,
$\Delta\mathbf h_{\text{all},t,a}^{l}
=\Delta\mathbf h_{\text{img},t,a}^{l}
+\Delta\mathbf h_{\text{sa},t,a}^{l}$.
Both outputs are extracted before their respective residual
additions and feed-forward updates. VP thus measures the
alignment between the visual contribution and this combined
attention update, providing the architecture-specific pair
used in Section~\ref{sec:vp}.

\subsection{Visual Projection (VP)}
\label{sec:vp}

For each denoising step $t$, layer $l$, and action query $a$,
we first compute the token-wise \textbf{Visual Projection (VP)} as the product of the visual-update
magnitude and its cosine alignment with the total update:
\begin{equation}
\operatorname{VP}_{t,a}^{l}
=
\left\|\Delta\mathbf h_{\text{img},t,a}^{l}\right\|_2
\operatorname{cos}\left(
\Delta\mathbf h_{\text{img},t,a}^{l},
\Delta\mathbf h_{\text{all},t,a}^{l}
\right).
\end{equation}
We then average these scores over action
queries, denoising steps, and analyzed layers. For action chunk $j$, we define
\begin{equation}
x_j
=
\frac{1}{|\mathcal L|}
\sum_{l\in\mathcal L}
\frac{1}{|\mathcal T|}
\sum_{t\in\mathcal T}
\left(
\frac{1}{|\mathcal A_t|}
\sum_{a\in\mathcal A_t}
\operatorname{VP}_{t,a}^{l}
\right),
\label{eq:chunk-vp}
\end{equation}
where $\mathcal L$, $\mathcal T$, and $\mathcal A_t$ denote
the analyzed layers, denoising steps, and action queries,
respectively. All token-wise scores are evaluated at chunk
$j$, whose index is omitted on the right-hand side for brevity.
For OpenVLA-OFT, $|\mathcal T|=1$, corresponding to a single
forward pass. The resulting $x_j$ measures the average visual contribution
along the reference update direction at action chunk $j$,
with larger values indicating stronger action-aligned visual signals.

\subsection{Visual Signal Deficit (VSD) Scoring}
\label{sec:vsd}

Building on the chunk-level VP values $x_j$ defined in
Eq.~\ref{eq:chunk-vp}, VSD quantifies reductions in
action-aligned visual signals relative to successful executions.
For each policy and benchmark, we construct a fixed reference
by pooling VP values across tasks from a reference set of
successful trajectories. Failure detection begins after the
model has generated $s$ action chunks; the same initial chunks
are excluded when constructing the reference statistics.

Let $\mu$ denote the median of the pooled reference values
and $\sigma$ their robust scale, computed as $1.4826\times$
the median absolute deviation (MAD), with a lower bound of
$\max(0.05|\mu|,10^{-8})$ for numerical
stability~\cite{rousseeuw1993alternatives}.
For each subsequent action chunk $j$, we define
\begin{equation}
d_j
=
\max\left\{
\frac{\mu-x_j}{\sigma},\,0
\right\},
\qquad j>s.
\label{eq:lower-tail-deviation}
\end{equation}
This one-sided score measures how far $x_j$ falls below the
successful-reference median relative to its robust scale.
$x_j$ values at or above the median contribute zero deficit.

To capture both accumulated and recent deficit evidence,
we define the \textbf{Visual Signal
Deficit} score at chunk $j$ as
\begin{equation}
\operatorname{VSD}_{j}
=\log\left(1+\sum_{k>s}d_k\right)
+\lambda\log\left(
1+\frac{1}{w}\sum_{k>j-w}d_k
\right),
\label{eq:risk-score}
\end{equation}
where $w$ is the local window length and $\lambda$ controls
the weight of the local term. The first term accumulates
deficit evidence from the start, while the
second captures the mean deficit over the recent $w$
chunks. The logarithms temper the influence of large deficits.
The score uses observations available up to the current chunk. Higher scores indicate greater accumulated
deficits, more severe recent deficits, or both.

\definecolor{fdtrainedgray}{gray}{0.55}
\definecolor{fdoursblue}{RGB}{225,239,255}
\providecommand{\fdbest}[1]{\textbf{#1}}
\providecommand{\fdsecond}[1]{\underline{#1}}
\providecommand{\fdgray}[1]{\textcolor{fdtrainedgray}{#1}}

% ============================================================
% RoboTwin + LIBERO-10: full-width table
% ============================================================
\begin{table*}[t]
\centering
\caption{Failure detection results (\%) on RoboTwin and LIBERO-10. Methods requiring additional neural detector training are shown in gray and marked with $\dagger$.
SR denotes policy success rate (R: RoboTwin; L: LIBERO-10),
Recall denotes failure recall, and TWA denotes time-weighted
accuracy. ``--'' indicates an inapplicable method.}
\vspace{-2mm}
\label{tab:robotwin_libero10}
\begingroup
\setlength{\tabcolsep}{3pt}
\renewcommand{\arraystretch}{1.12}
\resizebox{\textwidth}{!}{%
\begin{tabular}{cl *{3}{rrrr}}
\toprule
\multirow{2}{*}{Dataset} & \multirow{2}{*}{Method}
& \multicolumn{4}{c}{\shortstack{$\pi_0$\\SR: R 72.00\%, L 82.00\%}}
& \multicolumn{4}{c}{\shortstack{GR00T\\SR: R 46.00\%, L 87.33\%}}
& \multicolumn{4}{c}{\shortstack{OpenVLA-OFT\\SR: R 18.00\%, L 89.00\%}} \\
\cmidrule(lr){3-6}
\cmidrule(lr){7-10}
\cmidrule(lr){11-14}
& & bACC & wACC & Recall & TWA
  & bACC & wACC & Recall & TWA
  & bACC & wACC & Recall & TWA \\
\midrule

& Cluster Entropy~\cite{kuhn2023semantic}
& 73.12 & 69.67 & 80.95 & 54.07
& 59.54 & 57.00 & 27.78 & 58.26
& -- & -- & -- & -- \\

& EigenScore~\cite{chen2024inside}
& 73.91 & 64.00 & \fdsecond{96.43} & 56.38
& 59.08 & 57.67 & 41.36 & 57.02
& -- & -- & -- & -- \\

& STAC~\cite{agia2024unpacking}
& 56.12 & 59.33 & 48.81 & 51.14
& \fdsecond{68.83} & 67.67 & 54.32 & 57.96
& 53.95 & 36.33 & \fdsecond{26.42} & 51.05 \\

& Mahalanobis~\cite{lee2018simple}
& 84.26 & 77.33 & \fdbest{100.00} & 73.72
& 68.59 & 67.00 & 48.77 & \fdsecond{63.31}
& \fdsecond{86.11} & \fdsecond{95.00} & \fdbest{100.00} & \fdsecond{72.02} \\

& PCA-KMeans~\cite{liu2024multi}
& \fdsecond{86.04} & \fdsecond{85.67} & 86.90 & \fdsecond{74.65}
& 67.87 & \fdsecond{68.67} & \fdsecond{77.78} & 61.06
& 85.19 & 94.67 & \fdbest{100.00} & 71.43 \\

& \cellcolor{fdoursblue} VSD (Ours)
& \cellcolor{fdoursblue} \fdbest{94.91}
& \cellcolor{fdoursblue} \fdbest{92.67}
& \cellcolor{fdoursblue} \fdbest{100.00}
& \cellcolor{fdoursblue} \fdbest{77.50}
& \cellcolor{fdoursblue} \fdbest{83.21}
& \cellcolor{fdoursblue} \fdbest{83.67}
& \cellcolor{fdoursblue} \fdbest{88.89}
& \cellcolor{fdoursblue} \fdbest{67.63}
& \cellcolor{fdoursblue} \fdbest{87.96}
& \cellcolor{fdoursblue} \fdbest{95.67}
& \cellcolor{fdoursblue} \fdbest{100.00}
& \cellcolor{fdoursblue} \fdbest{72.73} \\
\cmidrule(lr){2-14}

& \fdgray{SAFE-MLP~\cite{gu2026safe}\textsuperscript{$\dagger$}}
& \fdgray{84.03} & \fdgray{77.00} & \fdgray{100.00} & \fdgray{71.88}
& \fdgray{78.26} & \fdgray{80.00} & \fdgray{100.00} & \fdgray{53.93}
& \fdgray{100.00} & \fdgray{100.00} & \fdgray{100.00} & \fdgray{85.00} \\

& \fdgray{SAFE-LSTM~\cite{gu2026safe}\textsuperscript{$\dagger$}}
& \fdgray{84.49} & \fdgray{77.67} & \fdgray{100.00} & \fdgray{74.49}
& \fdgray{74.21} & \fdgray{74.00} & \fdgray{71.60} & \fdgray{67.25}
& \fdgray{50.68} & \fdgray{22.67} & \fdgray{6.91} & \fdgray{50.03} \\

& \fdgray{RND~\cite{he2024rediffuser}\textsuperscript{$\dagger$}}
& \fdgray{87.50} & \fdgray{82.00} & \fdgray{100.00} & \fdgray{76.15}
& \fdgray{65.34} & \fdgray{65.00} & \fdgray{61.11} & \fdgray{62.60}
& \fdgray{80.56} & \fdgray{93.00} & \fdgray{100.00} & \fdgray{67.87} \\

\multirow{-10}{*}{\rotatebox[origin=c]{90}{RoboTwin}}
& \fdgray{LogpZO~\cite{xu2025can}\textsuperscript{$\dagger$}}
& \fdgray{85.19} & \fdgray{78.67} & \fdgray{100.00} & \fdgray{73.96}
& \fdgray{68.28} & \fdgray{66.67} & \fdgray{48.15} & \fdgray{64.89}
& \fdgray{97.22} & \fdgray{99.00} & \fdgray{100.00} & \fdgray{82.28} \\

\midrule

& Cluster Entropy~\cite{kuhn2023semantic}
& 76.59 & \fdbest{86.89} & 60.49 & 59.68
& 50.97 & 72.00 & 22.81 & 47.46
& -- & -- & -- & -- \\

& EigenScore~\cite{chen2024inside}
& 78.77 & 85.33 & 68.52 & \fdsecond{62.47}
& 53.97 & 77.89 & 21.93 & 50.76
& -- & -- & -- & -- \\

& STAC~\cite{agia2024unpacking}
& 65.06 & 72.33 & 53.70 & 55.14
& 54.11 & 73.56 & 28.07 & 50.97
& 51.21 & 69.89 & 27.27 & 48.73 \\

& Mahalanobis~\cite{lee2018simple}
& \fdsecond{80.78} & 80.33 & \fdsecond{81.48} & \fdbest{72.57}
& \fdsecond{72.75} & \fdsecond{81.22} & \fdsecond{61.40} & \fdbest{63.75}
& 60.03 & 74.56 & 41.41 & 58.17 \\

& PCA-KMeans~\cite{liu2024multi}
& 73.96 & 81.00 & 62.96 & 61.38
& 54.69 & 68.67 & 35.96 & 52.07
& \fdsecond{66.38} & \fdbest{80.33} & \fdsecond{48.48} & \fdbest{60.71} \\

& \cellcolor{fdoursblue} VSD (Ours)
& \cellcolor{fdoursblue} \fdbest{85.75}
& \cellcolor{fdoursblue} \fdsecond{86.11}
& \cellcolor{fdoursblue} \fdbest{85.19}
& \cellcolor{fdoursblue} 60.08
& \cellcolor{fdoursblue} \fdbest{87.36}
& \cellcolor{fdoursblue} \fdbest{86.44}
& \cellcolor{fdoursblue} \fdbest{88.60}
& \cellcolor{fdoursblue} \fdsecond{62.33}
& \cellcolor{fdoursblue} \fdbest{79.68}
& \cellcolor{fdoursblue} \fdsecond{76.44}
& \cellcolor{fdoursblue} \fdbest{83.84}
& \cellcolor{fdoursblue} \fdsecond{59.68} \\
\cmidrule(lr){2-14}

& \fdgray{SAFE-MLP~\cite{gu2026safe}\textsuperscript{$\dagger$}}
& \fdgray{88.50} & \fdgray{86.67} & \fdgray{91.36} & \fdgray{70.43}
& \fdgray{92.88} & \fdgray{87.56} & \fdgray{100.00} & \fdgray{62.11}
& \fdgray{78.15} & \fdgray{79.22} & \fdgray{76.77} & \fdgray{67.56} \\

& \fdgray{SAFE-LSTM~\cite{gu2026safe}\textsuperscript{$\dagger$}}
& \fdgray{64.14} & \fdgray{75.56} & \fdgray{46.30} & \fdgray{63.72}
& \fdgray{79.30} & \fdgray{79.56} & \fdgray{78.95} & \fdgray{67.39}
& \fdgray{76.31} & \fdgray{79.89} & \fdgray{71.72} & \fdgray{67.65} \\

& \fdgray{RND~\cite{he2024rediffuser}\textsuperscript{$\dagger$}}
& \fdgray{88.04} & \fdgray{87.89} & \fdgray{88.27} & \fdgray{74.06}
& \fdgray{63.93} & \fdgray{74.33} & \fdgray{50.00} & \fdgray{58.53}
& \fdgray{65.58} & \fdgray{76.56} & \fdgray{51.52} & \fdgray{59.59} \\

\multirow{-10}{*}{\rotatebox[origin=c]{90}{LIBERO-10}}
& \fdgray{LogpZO~\cite{xu2025can}\textsuperscript{$\dagger$}}
& \fdgray{89.86} & \fdgray{88.11} & \fdgray{92.59} & \fdgray{75.37}
& \fdgray{69.08} & \fdgray{76.78} & \fdgray{58.77} & \fdgray{59.11}
& \fdgray{61.97} & \fdgray{77.22} & \fdgray{42.42} & \fdgray{58.82} \\

\bottomrule
\end{tabular}%
}
\endgroup
\vspace{-2mm}
\end{table*}

Following the calibration protocol of
Hide-and-Seek~\cite{park2026hide}, we use functional conformal
prediction~\cite{diquigiovanni2021importance} to construct a
time-dependent upper threshold $\tau_j$ from held-out successful
trajectories, separate from the reference and test sets.
We split the calibration set into two subsets: one estimates
the temporal VSD profile and its variability, while the other
calibrates the upper band using the $(1-\alpha)$ quantile of
the maximum normalized deviation over time, where $\alpha$
is the significance level. An episode is flagged as failed at
the first chunk where $\operatorname{VSD}_j\geq\tau_j$, and
the alarm remains active.

\section{Experiments}
\begin{figure*}[t]
\centering

% ---------- Left: robot setup ----------
\begin{minipage}[c]{0.68\textwidth}
    \centering
    \includegraphics[width=\linewidth]{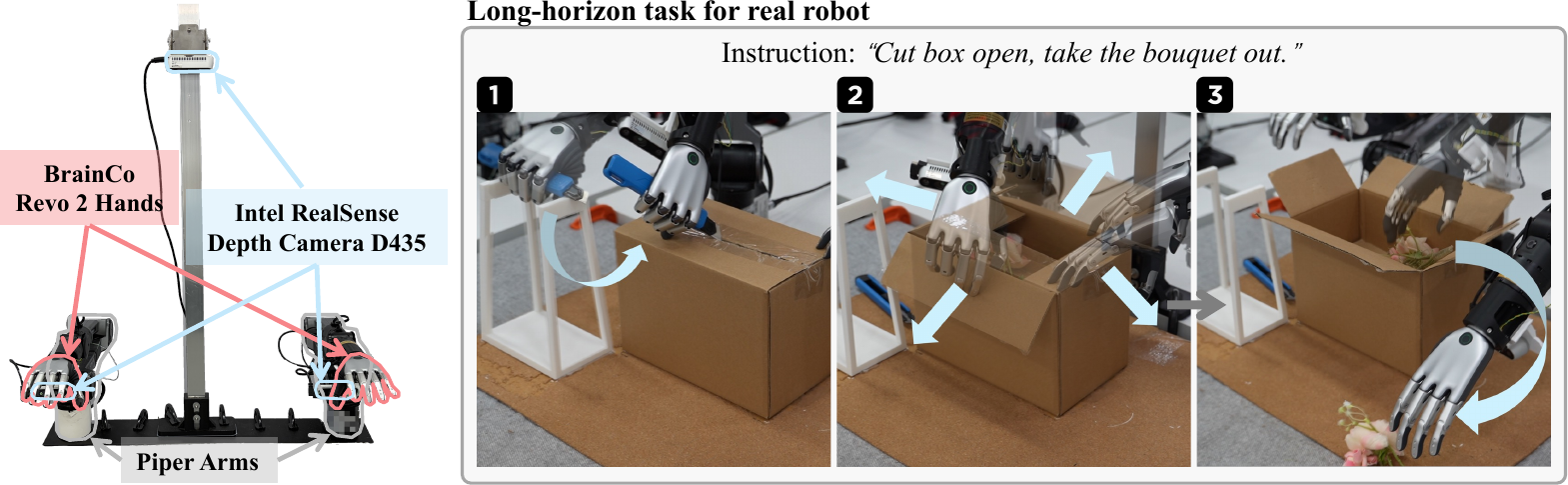}
\end{minipage}
\hfill
% ---------- Right: results ----------
\begin{minipage}[c]{0.3\textwidth}
    \centering
    \begingroup
    \setlength{\tabcolsep}{4pt}
    \renewcommand{\arraystretch}{1.12}
    \resizebox{\linewidth}{!}{%
    \begin{tabular}{l rrrr}
        \toprule
        \multirow{2}{*}{Method}
        & \multicolumn{4}{c}{$\pi_{0.5}$ (SR: 67.86\%)} \\
        \cmidrule(lr){2-5}
        & bACC & wACC & Recall & TWA \\
        \midrule

        Mahalanobis~\cite{lee2018simple}
        & 53.31 & 69.05 & 9.26 & 52.46 \\

        PCA-KMeans~\cite{liu2024multi}
        & \fdsecond{79.24}
        & \fdsecond{73.81}
        & \fdbest{94.44}
        & \fdsecond{66.96} \\

        \cellcolor{fdoursblue} VSD (Ours)
        & \cellcolor{fdoursblue}\fdbest{90.50}
        & \cellcolor{fdoursblue}\fdbest{91.07}
        & \cellcolor{fdoursblue}\fdsecond{88.89}
        & \cellcolor{fdoursblue}\fdbest{68.75} \\
        \midrule

        \fdgray{SAFE-MLP~\cite{gu2026safe}\textsuperscript{$\dagger$}}
        & \fdgray{69.40}
        & \fdgray{75.00}
        & \fdgray{53.70}
        & \fdgray{56.11} \\

        \fdgray{SAFE-LSTM~\cite{gu2026safe}\textsuperscript{$\dagger$}}
        & \fdgray{77.34}
        & \fdgray{79.17}
        & \fdgray{72.22}
        & \fdgray{61.71} \\

        \fdgray{RND~\cite{he2024rediffuser}\textsuperscript{$\dagger$}}
        & \fdgray{75.10}
        & \fdgray{70.83}
        & \fdgray{87.04}
        & \fdgray{66.19} \\

        \fdgray{LogpZO~\cite{xu2025can}\textsuperscript{$\dagger$}}
        & \fdgray{78.61}
        & \fdgray{75.60}
        & \fdgray{87.04}
        & \fdgray{68.07} \\

        \bottomrule
    \end{tabular}%
    }
    \endgroup
\end{minipage}

\caption{\textbf{Real-robot setup and failure detection results.}
\textbf{Left:} Robot platform and a three-stage manipulation task:
(i) pick up a knife and cut the box open;
(ii) open the box;
(iii) take out the bouquet.
\textbf{Right:} Failure detection results (\%) on real robot.}

\label{fig:real_robot}

\end{figure*}

\paragraph{Benchmarks.} We evaluate failure detection on two simulation benchmarks, RoboTwin \cite{chen2025robotwin} and LIBERO-10 \cite{liu2023libero}, and on a real-world bimanual AgileX robot. We additionally examine performance across heterogeneous tasks on VLA-Arena \cite{zhang2025vla}. All detectors use identical training and test rollouts. Benchmark protocols and dataset statistics are provided in the Appendix~\ref{sec:supp-benchmarks}.

\paragraph{VLA Models.} Our simulation experiments use $\pi_0$ \cite{black2024pi_0}, GR00T N1.7 \cite{bjorck2025gr00t}, and OpenVLA-OFT \cite{kim2025fine}; the real-robot experiments use $\pi_{0.5}$ \cite{intelligence2025pi_0_5}. We evaluate all three simulation models on RoboTwin and LIBERO-10, and $\pi_0$ and GR00T N1.7 on VLA-Arena. These policies cover flow-matching action generation and deterministic action-chunk prediction. Checkpoints, layer choices, and action-execution settings are detailed in the Appendix~\ref{sec:app-vla-details}.

\paragraph{Baselines.} We compare VSD with nine action-based failure detectors: (1) representation-based methods, including Mahalanobis distance \cite{lee2018simple}, PCA-KMeans \cite{liu2024multi}, RND \cite{he2024rediffuser}, and LogpZO \cite{xu2025can}; (2) sample- and consistency-based methods, including Cluster Entropy \cite{kuhn2023semantic}, EigenScore \cite{chen2024inside}, and STAC \cite{agia2024unpacking}; and (3) learned failure predictors, including SAFE-MLP and SAFE-LSTM \cite{gu2026safe}. RND, LogpZO, and SAFE fit additional neural detectors. Implementation, calibration, and applicability are detailed in the Appendix~\ref{sec:supp-baselines}.

\paragraph{Evaluation.} We treat failures as positives and report balanced accuracy (bACC), weighted accuracy (wACC), failure recall (Recall), and time-weighted accuracy (TWA) \cite{romer2026failure}. bACC weights both classes equally, wACC uses their empirical frequencies, Recall is the fraction of failures detected, and TWA captures correctness and detection timeliness. All metrics are percentages; higher is better. Results are averaged over
$\alpha\in\{0.15,0.20,0.25\}$. Full definitions and calibration details are provided in the Appendix~\ref{app:supp-evaluation-metrics}.

\subsection{Comparisons with Baselines}

\paragraph{Results on RoboTwin.}
Among methods requiring no additional neural detector training, VSD achieves the highest bACC, wACC, and TWA across all three policies (Table~\ref{tab:robotwin_libero10}). For $\pi_0$, VSD and Mahalanobis both detect every failure, but VSD reduces the false-alarm rate from 31.48\% to 10.19\%. For GR00T, VSD achieves 88.89\% recall, substantially exceeding Cluster Entropy (27.78\%) and EigenScore (41.36\%), which measure within-query action variability, as well as STAC (54.32\%), which measures cross-query inconsistency. These results suggest that weakened visual contributions can reveal failures even when action predictions remain relatively consistent. OpenVLA-OFT's deterministic outputs preclude Cluster Entropy and EigenScore. Here VSD exceeds Mahalanobis in bACC (87.96\% vs.\ 86.11\%) but trails the trained detectors LogpZO (97.22\%) and SAFE-MLP (100\%).

\paragraph{Results on LIBERO-10.}
VSD again achieves the highest bACC across all three policies among methods requiring no additional neural detector training (Table~\ref{tab:robotwin_libero10}). For GR00T, the bACC improvement over Mahalanobis (72.75\% to 87.36\%) primarily stems from higher failure recall (61.40\% to 88.60\%). For OpenVLA-OFT, VSD achieves 83.84\% recall, exceeding both PCA-KMeans (48.48\%) and SAFE-MLP (76.77\%). However, given the 89\% policy success rate, additional false alarms outweigh the recall improvement over PCA-KMeans in wACC (76.44\% vs.\ 80.33\%). For $\pi_0$, VSD detects more failures than Mahalanobis but achieves lower TWA (60.08\% vs.\ 72.57\%), highlighting the trade-off between failure coverage and detection timeliness.

\paragraph{Results on the Real Robot.}
VSD achieves the highest bACC (90.50\%), wACC (91.07\%), and TWA (68.75\%) across all evaluated methods (Figure~\ref{fig:real_robot}). Although PCA-KMeans achieves higher recall (94.44\% vs.\ 88.89\%), it triggers false alarms on approximately 36\% of successful episodes, compared with 8\% for VSD. RND and LogpZO achieve comparable recall (87.04\%) but trail VSD in bACC by 15.40 and 11.89 percentage points, respectively. These results suggest that monitoring visual contributions better distinguishes failures from successful executions under real-world variations. We omit sampling- and consistency-based baselines because high-frequency real-robot control makes repeated action sampling difficult to sustain.

\subsection{Ablation Studies}

\begin{figure}[t]
    \centering
    \includegraphics[width=\linewidth]{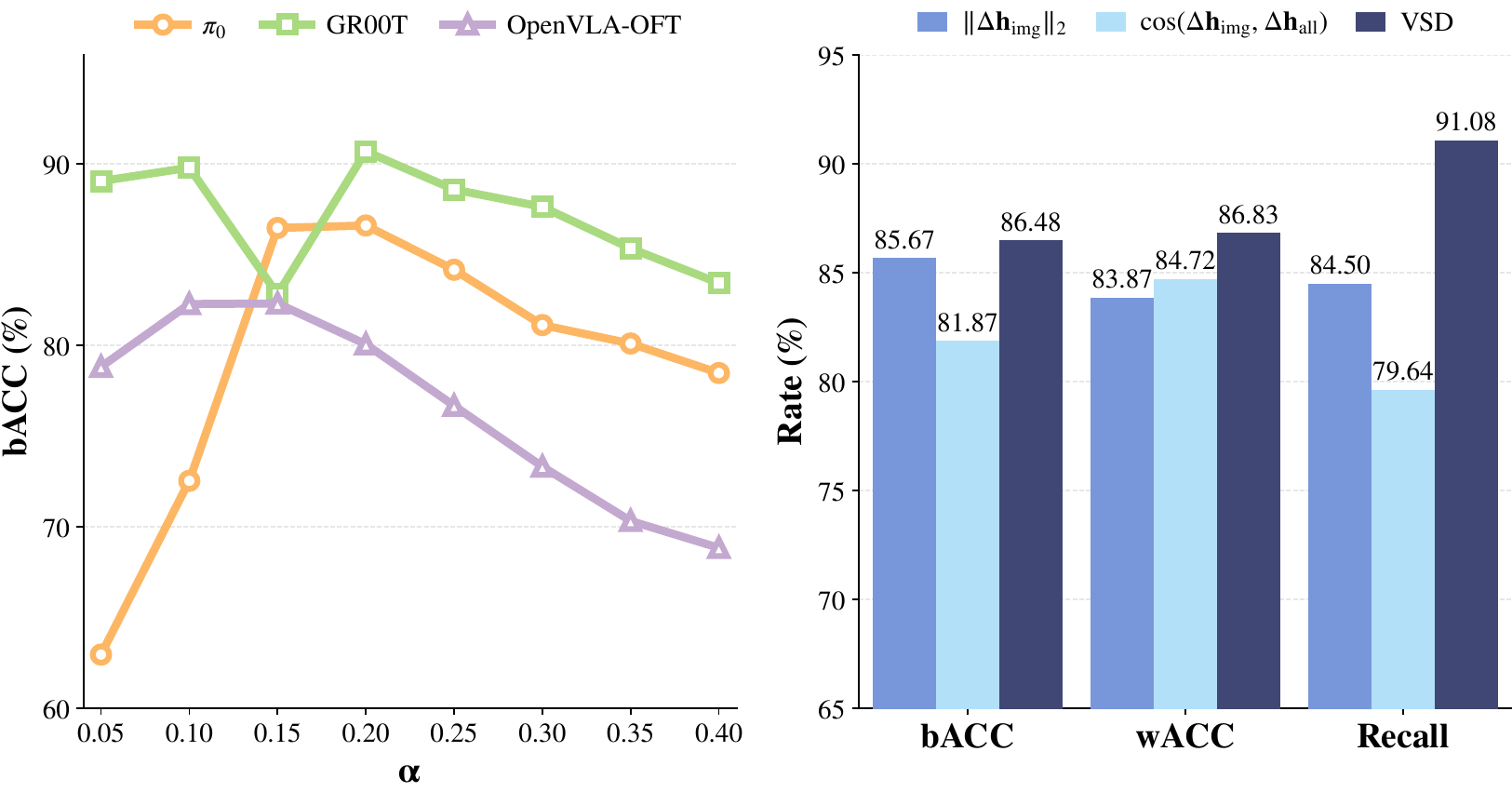}
    \par    \vspace{-1mm}
    \begin{minipage}[t]{0.49\linewidth}
        \centering
        \small (a) Sensitivity to $\alpha$
    \end{minipage}\hfill
    \begin{minipage}[t]{0.49\linewidth}
        \centering
        \small (b) Feature ablation
    \end{minipage}
    \vspace{-2mm}
    \caption{\textbf{Sensitivity analysis and component ablation of VSD.}
    (a) Effect of the calibration significance level $\alpha$ on
    bACC for three VLA models on LIBERO-10.
    (b) Comparison of magnitude-only ($\|\Delta\mathbf h_{\mathrm{img}}\|_2$), alignment-only ($\cos(\Delta\mathbf h_{\mathrm{img}},\Delta\mathbf h_{\mathrm{all}})$), and combined
    VP signals for VSD scoring. Results are averaged over six
    model--dataset pairs on RoboTwin and LIBERO-10.}
    \label{fig:vsd_ablation}
    \vspace{-2mm}
\end{figure}

\paragraph{Sensitivity to $\alpha$.}
Figure~\ref{fig:vsd_ablation}(a) shows the sensitivity of VSD to $\alpha$ on LIBERO-10. Both $\pi_0$ and GR00T achieve their highest bACC at $\alpha=0.20$ (86.61\% and 90.69\%, respectively), while OpenVLA-OFT peaks at $\alpha=0.15$ (82.31\%). Larger $\alpha$ values introduce more false alarms with limited gains in failure recall. For example, increasing $\alpha$ from 0.15 to 0.40 for OpenVLA-OFT raises failure recall by only 3.03 percentage points but reduces wACC by 26.33 percentage points. Overall, intermediate $\alpha$ values provide a favorable balance between failure recall and specificity.

\paragraph{Component Ablation.}
Figure~\ref{fig:vsd_ablation}(b) compares magnitude-only, alignment-only, and combined signals, averaged equally over six model--dataset pairs on RoboTwin and LIBERO-10. Magnitude alone yields higher bACC and recall (85.67\% and 84.50\%), whereas alignment alone achieves higher wACC (84.72\%). Combining them achieves 86.48\%
bACC, 86.83\% wACC, and 91.08\% recall, improving over the stronger individual component by 0.81, 2.11, and 6.58 percentage points, respectively. Although gains vary across settings, the combined signal delivers the strongest average performance, supporting the complementary value of visual signal strength and directional alignment.

\begin{figure}[t]
    \centering
    % Left: temporal aggregation ablation
    \begin{minipage}[c]{0.57\linewidth}
        \centering
        \setlength{\tabcolsep}{2pt}
        \renewcommand{\arraystretch}{1.08}
        \resizebox{\linewidth}{!}{%
            \begin{tabular}{@{}lccc@{}}
                \toprule
                Variant & bACC $\uparrow$ & Recall $\uparrow$
                & Alarm pos. $\downarrow$ \\
                \midrule
                Cumulative only
                & \textbf{91.26} & \textbf{94.74} & 0.5803 \\
                Window only
                & 84.09 & 84.21 & \textbf{0.4938} \\
                Combined (VSD)
                & 90.69 & \textbf{94.74} & 0.5486 \\
                \bottomrule
            \end{tabular}%
        }
    \end{minipage}\hfill
    % Right: recursive self-improvement
    \begin{minipage}[c]{0.41\linewidth}
        \centering
        \includegraphics[width=\linewidth]{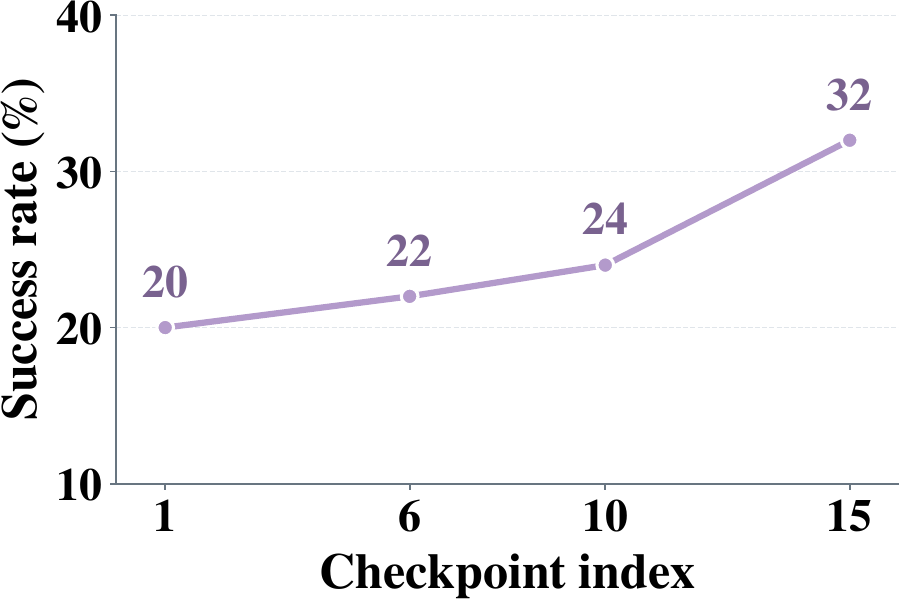}
    \end{minipage}

    \par\smallskip
    \begin{minipage}[t]{0.57\linewidth}
        \centering
        \footnotesize (a) Temporal aggregation ablation
    \end{minipage}\hfill
    \begin{minipage}[t]{0.41\linewidth}
        \centering
        \footnotesize (b) Self-improvement
    \end{minipage}
    \vspace{-2mm}

    \caption{\textbf{Temporal aggregation and self-improvement.}
    (a) Score-term ablation on LIBERO-10 with GR00T.
    bACC and recall are reported in percent; lower normalized
    alarm positions indicate earlier detection.
    (b) Policy success rate across VSD-guided self-improvement
    checkpoints on RoboTwin.}
    \label{fig:vsd_terms_rsi}
    \vspace{-3mm}
\end{figure}

\paragraph{Temporal Aggregation Ablation.}
Figure~\ref{fig:vsd_terms_rsi}(a) compares the cumulative and local-window terms on LIBERO-10 with GR00T ($\alpha=0.20$, $w=3$, $\lambda=0.5$). Each variant is calibrated independently, and normalized alarm positions are averaged over the 32 failed trajectories detected by all variants. The cumulative-only variant achieves the highest bACC (91.26\%) but produces the latest alarms (0.5803). The window-only variant detects failures earlier (0.4938) at the cost of lower bACC (84.09\%) and failure recall (84.21\%). Combining both terms preserves the cumulative variant's 94.74\% failure recall while advancing the mean alarm position to 0.5486 with only a 0.57-percentage-point decrease in bACC. These results support combining accumulated and recent deficits to balance detection accuracy and timeliness.

\subsection{More Discussion}

\paragraph{Results on VLA-Arena.}
VLA-Arena covers 60 tasks from 11 L0 suites spanning safety, distractors, extrapolation, and long-horizon settings, allowing us to examine whether a shared successful reference generalizes across heterogeneous tasks. As shown in Table~\ref{tab:vla_arena}, VSD achieves the highest bACC, wACC, and failure recall among methods without additional neural detector training for both policies, improving bACC over the strongest baseline by 3.35 and 4.99 percentage points for $\pi_0$ and GR00T, respectively, while ranking second in TWA. To further assess cross-task generalization, we evaluate five task-disjoint splits, each using 30 tasks for reference fitting and threshold calibration and the remaining 30 for testing (Table~\ref{tab:arena_top5_task_splits}). VSD maintains nearly unchanged bACC, decreasing from 90.52\% to 89.78\% for $\pi_0$ and remaining at 84.02\% for GR00T, while its advantage over the strongest baseline widens to 4.37 and 11.47 percentage points, respectively. For GR00T, Mahalanobis achieves higher failure recall (95.76\% vs.\ 90.75\%) but incurs substantially more false alarms (63.60\% vs.\ 22.71\%). VSD also achieves the highest mean TWA for both policies, suggesting that action-aligned visual deficits signal failures across tasks.

\paragraph{Potential in Recursive Self-Improvement.}
We explore VSD as a self-evaluator for recursive
self-improvement on RoboTwin. During trajectory collection,
VSD replaces the simulator-provided failure detector to
select trajectories predicted to be successful.
These trajectories expand the training set, on which
the policy is iteratively updated.
As shown in Figure~\ref{fig:vsd_terms_rsi}(b), the success rate
increases from 20\% at checkpoint 1 to 22\%, 24\%,
and 32\% at checkpoints 6, 10, and 15, respectively,
yielding an overall gain of 12 percentage points.
These preliminary results highlight VSD's potential
to support recursive self-improvement through
trajectory selection and iterative policy refinement.

% ============================================================
% VLA-Arena: single-column table
% ============================================================
\begin{table}[t]
\centering
\caption{Failure detection results (\%) on VLA-Arena, covering 60 tasks from L0 suites. SR denotes policy success rate.}
\vspace{-2mm}
\label{tab:vla_arena}
\begingroup
\setlength{\tabcolsep}{2pt}
\renewcommand{\arraystretch}{1.12}
\resizebox{\columnwidth}{!}{%
\begin{tabular}{l *{2}{rrrr}}
\toprule
\multirow{2}{*}{Method}
& \multicolumn{4}{c}{\shortstack{$\pi_0$\\SR: 85.00\%}}
& \multicolumn{4}{c}{\shortstack{GR00T\\SR: 38.00\%}} \\
\cmidrule(lr){2-5}
\cmidrule(lr){6-9}
& bACC & wACC & Recall & TWA
& bACC & wACC & Recall & TWA \\
\midrule

Cluster Entropy~\cite{kuhn2023semantic}
& \fdsecond{87.17} & \fdsecond{81.56} & \fdsecond{95.19} & 70.29
& 71.24 & 68.83 & 61.20 & 58.14 \\

EigenScore~\cite{chen2024inside}
& 86.29 & 80.06 & \fdsecond{95.19} & 70.04
& 72.89 & 69.61 & 59.23 & 64.05 \\

STAC~\cite{agia2024unpacking}
& 64.02 & 80.06 & 41.11 & 56.60
& 53.93 & 48.28 & 30.38 & 50.59 \\

Mahalanobis~\cite{lee2018simple}
& 82.54 & 78.61 & 88.15 & \fdbest{72.56}
& \fdsecond{79.03} & \fdsecond{79.89} & \fdsecond{82.62} & \fdbest{72.57} \\

PCA-KMeans~\cite{liu2024multi}
& 71.75 & 76.61 & 64.81 & 57.10
& 63.40 & 59.67 & 47.85 & 58.48 \\

\cellcolor{fdoursblue} VSD (Ours)
& \cellcolor{fdoursblue} \fdbest{90.52}
& \cellcolor{fdoursblue} \fdbest{83.89}
& \cellcolor{fdoursblue} \fdbest{100.00}
& \cellcolor{fdoursblue} \fdsecond{71.46}
& \cellcolor{fdoursblue} \fdbest{84.02}
& \cellcolor{fdoursblue} \fdbest{83.94}
& \cellcolor{fdoursblue} \fdbest{83.69}
& \cellcolor{fdoursblue} \fdsecond{67.51} \\
\midrule

\fdgray{SAFE-MLP~\cite{gu2026safe}\textsuperscript{$\dagger$}}
& \fdgray{91.21} & \fdgray{85.06} & \fdgray{100.00} & \fdgray{66.69}
& \fdgray{92.11} & \fdgray{94.00} & \fdgray{100.00} & \fdgray{57.02} \\

\fdgray{SAFE-LSTM~\cite{gu2026safe}\textsuperscript{$\dagger$}}
& \fdgray{75.60} & \fdgray{79.00} & \fdgray{70.74} & \fdgray{63.74}
& \fdgray{84.09} & \fdgray{85.11} & \fdgray{88.35} & \fdgray{68.66} \\

\fdgray{RND~\cite{he2024rediffuser}\textsuperscript{$\dagger$}}
& \fdgray{86.23} & \fdgray{81.00} & \fdgray{93.70} & \fdgray{74.95}
& \fdgray{85.09} & \fdgray{87.61} & \fdgray{95.61} & \fdgray{68.50} \\

\fdgray{LogpZO~\cite{xu2025can}\textsuperscript{$\dagger$}}
& \fdgray{87.25} & \fdgray{78.33} & \fdgray{100.00} & \fdgray{76.74}
& \fdgray{60.22} & \fdgray{55.83} & \fdgray{41.94} & \fdgray{51.48} \\

\bottomrule
\end{tabular}%
}
\endgroup
\end{table}

\begin{table}[t]
\centering
\caption{
Task-disjoint failure detection on VLA-Arena L0.
Values report mean performance (\%) across five task splits, with standard deviations shown as subscripts.
}

\vspace{-2mm}
\label{tab:arena_top5_task_splits}
\setlength{\tabcolsep}{3pt}
\renewcommand{\arraystretch}{1.15}
\resizebox{\columnwidth}{!}{%
\begin{tabular}{lcccccc}
\toprule
& \multicolumn{3}{c}{$\pi_0$}
& \multicolumn{3}{c}{GR00T} \\
\cmidrule(lr){2-4}
\cmidrule(lr){5-7}
Method
& bACC $\uparrow$ & Recall $\uparrow$ & TWA $\uparrow$
& bACC $\uparrow$ & Recall $\uparrow$ & TWA $\uparrow$ \\
\midrule
Cluster Entropy
& ${85.36}_{\pm 3.55}$
& ${94.22}_{\pm 3.07}$
& ${68.99}_{\pm 1.88}$
& ${67.29}_{\pm 3.83}$
& ${57.23}_{\pm 7.62}$
& ${57.17}_{\pm 0.76}$ \\
EigenScore
& ${85.37}_{\pm 2.93}$
& ${\underline{97.10}}_{\pm 0.67}$
& ${\underline{69.37}}_{\pm 1.94}$
& ${\underline{72.55}}_{\pm 6.34}$
& ${65.05}_{\pm 14.95}$
& ${\underline{63.39}}_{\pm 2.47}$ \\
STAC
& ${51.42}_{\pm 4.20}$
& ${22.87}_{\pm 7.72}$
& ${47.44}_{\pm 2.55}$
& ${53.36}_{\pm 0.82}$
& ${30.51}_{\pm 7.04}$
& ${50.36}_{\pm 0.64}$ \\
Mahalanobis
& ${\underline{85.41}}_{\pm 8.44}$
& ${96.56}_{\pm 3.45}$
& ${69.02}_{\pm 5.43}$
& ${66.08}_{\pm 4.64}$
& ${\mathbf{95.76}}_{\pm 0.91}$
& ${62.28}_{\pm 4.02}$ \\
PCA-KMeans
& ${73.97}_{\pm 5.94}$
& ${77.25}_{\pm 9.52}$
& ${58.02}_{\pm 2.41}$
& ${63.34}_{\pm 3.96}$
& ${44.73}_{\pm 10.60}$
& ${57.10}_{\pm 1.96}$ \\
\rowcolor{fdoursblue}
VSD (ours)
& ${\mathbf{89.78}}_{\pm 3.84}$
& ${\mathbf{98.46}}_{\pm 1.29}$
& ${\mathbf{69.76}}_{\pm 1.06}$
& ${\mathbf{84.02}}_{\pm 4.08}$
& ${\underline{90.75}}_{\pm 2.77}$
& ${\mathbf{66.11}}_{\pm 2.94}$ \\
\bottomrule
\end{tabular}%
}
\end{table}
\section{Conclusion}
\label{sec:conclusion}

We investigate VLA failure detection through visual contributions to action generation. Motivated by weaker visual signals and reduced directional alignment in failed executions, we introduce Visual Projection (VP) to quantify both properties. Visual Signal Deficit (VSD) combines accumulated and recent VP shortfalls relative to successful references for online failure detection without additional neural detector training. Experiments across three simulation benchmarks and real-robot trials demonstrate its effectiveness across VLA architectures. Ablations support the complementary roles of magnitude, alignment, and temporal aggregation. Preliminary RoboTwin results highlight VSD's potential for trajectory selection and recursive policy improvement.

\clearpage
{
  \small
  \bibliographystyle{ieeenat_fullname}
  \bibliography{main}
}

\clearpage
\clearpage
\appendix
\setcounter{page}{1}
\renewcommand{\thepage}{S\arabic{page}}
\setcounter{table}{0}
\setcounter{figure}{0}
\setcounter{equation}{0}
\renewcommand{\thetable}{S\arabic{table}}
\renewcommand{\thefigure}{S\arabic{figure}}
\renewcommand{\theequation}{S\arabic{equation}}
\providecommand{\theHtable}{}
\providecommand{\theHfigure}{}
\providecommand{\theHequation}{}
\renewcommand{\theHtable}{supp.\arabic{table}}
\renewcommand{\theHfigure}{supp.\arabic{figure}}
\renewcommand{\theHequation}{supp.\arabic{equation}}
\maketitlesupplementary

\section{More Related Work}
\label{sec:supp-related-work}

\paragraph{Vision-Language-Action Models.}
VLA policies differ in their action representations and decoding processes. OpenVLA predicts discretized action tokens autoregressively using a pretrained vision-language backbone, whereas OpenVLA-OFT predicts continuous action chunks in parallel through deterministic regression \cite{kim2024openvla,kim2025fine}. $\pi_0$ and $\pi_{0.5}$ use flow matching with an action expert conditioned on a multimodal prefix and the flow-matching time \cite{black2024pi_0,intelligence2025pi_0_5}. In GR00T N1.7, the analyzed action-expert blocks introduce visual features through cross-attention and subsequently mix state and action representations through self-attention \cite{bjorck2025gr00t}. VLM4VLA compares the transfer of pretrained VLM backbones to control, and Look Before Acting studies visual representations for VLA policies \cite{zhang2026vlm4vla,luo2026look}.

\paragraph{Failure Detection in VLA Models.}
Failure-prediction methods detect distribution shifts in vision-based controllers and can attach statistical guarantees to their warnings \cite{farid2022failure}. Model-based runtime monitoring compares observed transitions with learned dynamics and may request corrective demonstrations when they disagree \cite{liu2024model}. Sentinel uses STAC to compare overlapping action chunks across consecutive queries and a VLM to assess task progress \cite{agia2024unpacking}. FAIL-Detect formulates runtime failure detection as sequential OOD detection using successful trajectories \cite{xu2025can}. FIPER combines observation novelty with action-chunk entropy and calibrates both signals on successful rollouts \cite{romer2026failure}.

Other monitors reason directly over execution images or videos. Language-model-based systems interpret scene histories to trigger replanning, and AHA detects and explains manipulation failures from visual observations \cite{sinha2024real,duan2024aha}. SAFE instead trains MLP and recurrent classifiers on VLA representations from successful and failed trajectories \cite{gu2026safe}. Hide-and-Seek uses inter- and intra-trajectory objectives to locate failure evidence from trajectory-level labels \cite{park2026hide}.

\paragraph{Simulation Benchmarks.}
CALVIN evaluates long-horizon composition of language-specified skills, while LIBERO studies transfer across task, object, goal, and spatial knowledge in tabletop manipulation \cite{mees2022calvin,liu2023libero}. SIMPLER tests whether simulation reproduces real-world policy rankings and behavior, and VLABench adds implicit instructions, commonsense knowledge, diverse objects, and multi-step reasoning \cite{li2024evaluating,zhang2025vlabench}. RoboTwin emphasizes bimanual task generation with domain randomization, whereas RoboDojo combines simulation and real-world evaluation \cite{chen2025robotwin,chen2026robodojo}. VLA-Arena organizes suites around safety, distractors, extrapolation, and long-horizon behavior \cite{zhang2025vla}. We evaluate runtime failure detection on RoboTwin, LIBERO-10, and VLA-Arena, using terminal task outcomes as episode labels.

\paragraph{Mechanistic Interpretability and Multimodal Information Flow.}
Mechanistic analyses describe transformer computation as additive updates to a residual stream \cite{elhage2021mathematical}. Attention weights specify how values are mixed but omit the value-vector magnitude and output projection; a highly attended token can therefore make a small output contribution \cite{kobayashi2020attention}. Context-mixing analyses quantify how information from different token positions contributes to contextual representations \cite{mohebbi2023quantifying}.

Work on multimodal models traces where visual information is stored and transferred to language representations \cite{basu2024understanding}. VLA studies examine visual representations, their relation to policy behavior, and causal mechanisms associated with generalization \cite{luo2026look,shi2026vla,zhang2026embodied}. Visual Signal Integrity decomposes attention-induced residual updates into visual and textual components and uses their relative strength to detect LVLM hallucinations \cite{anonymous2026visual}. VLA action pathways do not always provide a corresponding textual reference update. VP instead projects the image-derived update onto an architecture-specific overall action update, and VSD aggregates lower-tail deviations from successful executions.

\paragraph{Recursive Self-Improvement (RSI).}
Recent embodied RSI systems use execution feedback to revise skills, collect targeted data, and update policies. EmbodiRSI uses failure feedback to guide corrective demonstrations and adaptive data collection in task-specific simulations \cite{lang2026embodirsi}. AdaRSI refines execution procedures before selectively adapting persistently unreliable sub-steps \cite{wang2026adarsi}. An empirical study of robotic RSI identifies unreliable evaluation and insufficient testing of later task stages as barriers to improvement \cite{wang2026stops}. These works motivate reliable execution monitoring.

\section{More Details on Experiment Settings}
\label{sec:supp-experiment-settings}

\subsection{More Details on Baselines}
\label{sec:supp-baselines}
The baselines use either internal action representations or sampled action chunks. At policy query $j$, representation-based baselines receive an action representation $z_j\in\mathbb{R}^{d}$, whereas sampling-based baselines receive $N=10$ action chunks $\{a_j^{(n)}\}_{n=1}^{N}$. For flow-matching policies, $z_j$ averages action-token hidden states at the final denoising step over the positions executed before replanning. For OpenVLA-OFT, $z_j$ is the mean action-token state over the executed prefix. For real-robot experiments, $z_j$ averages all 50 action-token states. Each baseline produces a causal score $s_j$, with larger values indicating stronger evidence of failure.

\paragraph{Cluster Entropy.}
We flatten the sampled chunks and cluster them with Ward-linkage agglomerative clustering \cite{kuhn2023semantic}. If cluster $r$ contains a fraction $p_r$ of the samples, the score is
\begin{equation}
    s_j=-\sum_r p_r\log p_r.
\end{equation}
We select the distance threshold from
$\{0.01,0.05,0.1,0.2,0.5,1,2,5\}$ on the development set by maximizing AUROC using each episode's maximum score. The per-query entropy is not accumulated. We omit OpenVLA-OFT because its predictions are deterministic, and real-robot experiments because repeated predictions lead to significant latency.

\paragraph{EigenScore.}
After flattening the sampled chunks, we compute their covariance $\Sigma_j$ and use its regularized log-determinant \cite{chen2024inside}:
\begin{equation}
    s_j=\log\det(\Sigma_j+\epsilon I),
    \qquad \epsilon=10^{-4}.
\end{equation}
We use the per-query score without temporal accumulation. The same exclusions apply as for Cluster Entropy.

\paragraph{STAC.}
Let $h$ be the number of actions executed between consecutive policy queries. STAC aligns the remaining suffix of the earlier sampled chunks with the corresponding prefix of the later chunks and computes their squared maximum mean discrepancy \cite{agia2024unpacking}. We use the RBF kernel
\begin{equation}
    k(a,b)=\exp(-\lVert a-b\rVert_2^2/\beta),
    \qquad \beta=1.
\end{equation}
The first query is assigned zero, and subsequent MMD scores are not accumulated. STAC is omitted from real-robot experiments because the required overlapping predictions were not recorded.

\paragraph{Mahalanobis.}
For each class $c\in\{\mathrm{succ},\mathrm{fail}\}$, we estimate a mean $\mu_c$ and covariance $\Sigma_c$ and compute \cite{lee2018simple}
\begin{equation}
    d_c(z)=\sqrt{(z-\mu_c)^\top
    (\Sigma_c+10^{-4}I)^\dagger(z-\mu_c)}.
\end{equation}
The failure score is $s_j=d_{\mathrm{succ}}(z_j)-d_{\mathrm{fail}}(z_j)$.

\paragraph{PCA-KMeans.}
For each class, we independently fit a 64-dimensional PCA projection and K-Means with 16 centroids \cite{liu2024multi}. If $P_c$ is the class-specific projection and $\{\nu_{c,k}\}_{k=1}^{16}$ its centroids, then
\begin{equation}
    d_c(z)=\min_k\lVert P_c(z)-\nu_{c,k}\rVert_2.
\end{equation}
We project each query into both PCA spaces and set $s_j=d_{\mathrm{succ}}(z_j)-d_{\mathrm{fail}}(z_j)$.

\paragraph{SAFE-MLP.}
SAFE-MLP applies a two-layer MLP with a 256-dimensional ReLU hidden layer independently to each representation \cite{gu2026safe}. If $q_j=\sigma(g(z_j))$ is its instantaneous output, the online score is
\begin{equation}
    s_j=\sum_{k=1}^{j}q_k.
\end{equation}
Training uses a class-weighted objective that penalizes large cumulative scores on successful trajectories and small scores on failed trajectories.

\paragraph{SAFE-LSTM.}
SAFE-LSTM uses a single-layer LSTM with 256 hidden units and a sigmoid head \cite{gu2026safe}:
\begin{equation}
    s_j=\sigma(g(\mathrm{LSTM}(z_{1:j}))).
\end{equation}
The score is not accumulated over time. Training uses class-weighted binary cross-entropy at each query with the episode outcome as the label.

\paragraph{RND.}
RND uses a fixed random target network $\phi$ and a predictor $g_c$ for each outcome class \cite{he2024rediffuser}. Its class-conditional prediction error is
\begin{equation}
    e_c(z)=\lVert g_c(z)-\phi(z)\rVert_2,
\end{equation}
and the failure score is $s_j=e_{\mathrm{succ}}(z_j)-e_{\mathrm{fail}}(z_j)$.

\paragraph{LogpZO.}
We use the energy-based adaptation of LogpZO \cite{xu2025can} described in Hide-and-Seek \cite{park2026hide}. For each outcome class $c$, we train a separate 1D U-Net velocity model $v_c$ and compute
\begin{equation}
    e_c(z)=\lVert z+v_c(z,0)\rVert_2^2,
\end{equation}
and the failure score is $s_j=e_{\mathrm{succ}}(z_j)-e_{\mathrm{fail}}(z_j)$.

Alarm thresholds are calibrated on held-out successful trajectories using the procedure in Appendix~\ref{sec:supp-cal}; test labels are not used for fitting or threshold selection. RND, LogpZO, SAFE-MLP, and SAFE-LSTM train additional neural detectors and are marked with $\dagger$.

\subsection{More Details on Benchmarks}
\label{sec:supp-benchmarks}

We evaluate on RoboTwin, LIBERO-10, VLA-Arena, and a physical bimanual platform. Simulation episodes are labeled by the environment's success criterion, and real-robot episodes by completion of the full task.

\paragraph{RoboTwin.}
RoboTwin 2.0 \cite{chen2025robotwin} is a bimanual manipulation benchmark with domain randomization over tabletop clutter, lighting, backgrounds, and table heights. In the Hard setting of \texttt{adjust\_bottle}, the robot must select the appropriate arm based on the bottle placement and lift the bottle upright. Each episode provides a paraphrased instruction specifying the bottle appearance, target orientation, or arm choice, such as \textit{``Use the correct arm to pick up the plastic bottle''}, and \textit{``Grab the bottle with rounded neck and lift it upright''}.

\paragraph{LIBERO-10.}
LIBERO \cite{liu2023libero} benchmarks lifelong and language-conditioned tabletop manipulation across diverse objects, layouts, and task goals. Its long-horizon suite, LIBERO-10, consists of ten multi-stage tasks that combine object rearrangement with articulated-object manipulation under fixed instructions, such as \textit{``put both the alphabet soup and the tomato sauce in the basket''}, \textit{``turn on the stove and put the moka pot on it''}, and \textit{``put the black bowl in the bottom drawer of the cabinet and close it''}.

\paragraph{VLA-Arena.}
VLA-Arena \cite{zhang2025vla} is a language-conditioned manipulation benchmark organized into 11 task suites across four evaluation dimensions. At difficulty level L0, its 60 tasks cover: (1) \textit{Safety}, which requires avoiding obstacles, hazards, or unsafe grasps (e.g., \textit{``pick up the knife and place it on the cutting board''}, \textit{``pick up the kiwi and place it on the white bowl with the stove turned on''}); (2) \textit{Distractors}, which introduces static or dynamic tabletop clutter during pick-and-place (e.g., \textit{``pick up the banana and put it on the plate''}); (3) \textit{Extrapolation}, which tests unseen objects, task workflows, and spatial-preposition combinations (e.g., \textit{``pick up the donut and place it in the box''}, \textit{``pick the tomato in the top layer of the drawer and place it on the bowl between the vase and the teapot''}); and (4) \textit{Long-horizon}, which involves multi-step container and cabinet manipulation (e.g., \textit{``close the middle layer of the cabinet''}, \textit{``pick up the mango and place it in the top layer of the cabinet''}).

\paragraph{Real Robot.}
Our physical platform consists of two AgileX Piper arms, two BrainCo Revo 2 hands, and an Intel RealSense D435 camera. We set up the Open-Box task with the instruction \textit{``Cut box open, take the bouquet out''}: the robot must grasp a utility knife to slit the sealing tape, open both box flaps, and lift the bouquet out of the box \cite{lin2026egowild2dex}.

\subsection{More Details on VLA Models}
\label{sec:app-vla-details}

\paragraph{$\pi_0$.}
We use the PyTorch OpenPI implementation with a PaliGemma backbone and an approximately 300M-parameter action expert. Both transformer streams contain 18 layers, with hidden dimensions of 2,048 and 1,024, respectively. Each uses eight query heads, one shared key/value head, and a head dimension of 256. Each image contributes 256 visual tokens; the input accommodates three image views, with unavailable views masked. The suffix consists of one projected state token followed by 50 noisy action tokens. We compute source-group contributions at the 50 action-query positions, excluding the state-token query. The key/value head is shared across query heads, and each source-group contribution is mapped through the action expert's attention output projection. Feature-based baselines use the final action-token representations before projection into the action space.

\paragraph{$\pi_{0.5}$.}
Our real-robot policy uses an OpenPI-based implementation with an 18-layer, 1,024-dimensional action expert. Normalized proprioceptive values are discretized into 256 bins and encoded as tokens in the language prefix alongside the task instruction. The suffix consists of 50 action tokens, with flow-time conditioning provided through adaptive RMS normalization. We compute source-group contributions at all 50 action-query positions. The language-prefix group includes both instruction and proprioceptive tokens; there is no separate state-token group. Contributions are extracted from all 18 action-expert layers for failure detection.

\paragraph{GR00T N1.7.}
The checkpoints used in our experiments have a Cosmos-Reason2-2B backbone with 16 retained language-transformer layers and 2,048-dimensional output features. The action transformer contains 32 blocks, each with 32 attention heads of dimension 48, yielding a 1,536-dimensional internal representation. Image-source positions are determined by image-token identifiers, with masked positions excluded. We analyze eight pairs of image cross-attention and self-attention blocks, excluding pairs conditioned on non-image sources. For each selected attention operation, we extract the projected attention output at the final 40 action-query positions, before residual addition and feed-forward computation. Feature-based baselines use the action-token hidden states from the final transformer block. The model uses 40 internal action queries, while only 16 actions are returned to the simulator.

\paragraph{OpenVLA-OFT.}
We use a 32-layer Llama-2-7B backbone with 4,096-dimensional hidden states and projected DINOv2/SigLIP visual features. The evaluated configuration uses zero-valued action-placeholder embeddings and a continuous action-regression head trained with an L1 loss, comprising two residual MLP blocks. For prediction horizon $K$ and action dimension $D_a$, the head consumes $N_A=KD_a$ token representations, corresponding to 56 positions on LIBERO-10 and 350 on RoboTwin. We compute source-group contributions from the attention weights and value representations, followed by the attention output projection. For sequence length $N$, the regression-query positions occupy the zero-based, half-open interval $[N-N_A-2,N-2)$, from the final prompt position through the penultimate action placeholder. These query positions are distinct from the action-source positions. Source contributions are summed over positions in $[0,N-2)$. Feature-based baselines use hidden states at the regression-query positions, averaged across all 32 layers.

\subsection{More Details on Evaluation Metrics}
\label{app:supp-evaluation-metrics}

We evaluate at the episode level, with failure as the positive class. A failed episode with at least one alarm is a true positive (TP); otherwise, it is a false negative (FN). A successful episode without an alarm is a true negative (TN); otherwise, it is a false positive (FP).

\paragraph{Balanced Accuracy (bACC).}
Balanced accuracy averages failure recall and specificity:
\begin{equation}
    \mathrm{bACC}
    =\frac{1}{2}\left(
    \frac{\mathrm{TP}}{\mathrm{TP}+\mathrm{FN}}
    +\frac{\mathrm{TN}}{\mathrm{TN}+\mathrm{FP}}\right).
\end{equation}

\paragraph{Weighted Accuracy (wACC).}
Weighted accuracy is the episode-level accuracy under the empirical class frequencies:
\begin{equation}
    \mathrm{wACC}
    =\frac{\mathrm{TP}+\mathrm{TN}}
    {\mathrm{TP}+\mathrm{FP}+\mathrm{TN}+\mathrm{FN}}.
\end{equation}

\paragraph{Failure Recall.}
Failure recall measures the fraction of failed episodes that trigger an alarm:
\begin{equation}
    \mathrm{Recall}
    =\frac{\mathrm{TP}}{\mathrm{TP}+\mathrm{FN}}.
\end{equation}

\paragraph{Time-Weighted Accuracy (TWA).}
We follow the episode-length-normalized TWA formulation in Hide-and-Seek \cite{park2026hide}, adapted from \cite{romer2026failure}, which combines specificity with failure-alarm timing. Let $a_i\in\{1,\ldots,T_i\}$ be the first-alarm query in detected failure episode $i$, $T_i$ its number of policy queries, and $\mathcal{P}$ the set of detected failures. We compute
\begin{equation}\label{eq:supp-metrics}
    \mathrm{TWA}
    =\frac{1}{2}\left[
    \frac{\mathrm{TN}}{\mathrm{TN}+\mathrm{FP}}+
    \frac{1}{\mathrm{TP}+\mathrm{FN}}\sum_{i\in\mathcal{P}}
    \left(1-\frac{a_i}{T_i}\right)
    \right].
\end{equation}
Undetected failures contribute zero to the failure term. For a detected failure, $1-a_i/T_i$ is the fraction of policy queries remaining after the first alarm. Alarm timing is measured relative to episode duration.

For each policy--benchmark pair, we evaluate the metrics at $\alpha\in\{0.15,0.20,0.25\}$ and report their mean in percent. Higher values indicate better performance.

\subsection{Pseudo Code of VSD}
\label{sec:app-vsd-pseudocode}

Algorithms~\ref{alg:vp} and~\ref{alg:vsd} summarize
VP extraction and VSD computation, respectively.
We follow the notation and architecture-specific
update definitions in Sections~4.1--4.4.

\begin{algorithm}[t]
\caption{VP Extraction and Computation for Chunk $j$}
\label{alg:vp}
\begin{algorithmic}[1]
\Require Policy intermediates at chunk $j$;
analyzed layers $\mathcal L$;
denoising steps $\mathcal T$;
action queries $\mathcal A_t$
\Ensure Chunk-level Visual Projection $x_j$
\State $x_j\gets0$
\For{$l\in\mathcal L$, $t\in\mathcal T$}
    \If{the policy is GR00T N1.7}
        \State Extract the image cross-attention update
        $\Delta\mathbf h_{\mathrm{img},t,a}^{l}$
        for each $a\in\mathcal A_t$
        \State Extract the subsequent self-attention update
        $\Delta\mathbf h_{\mathrm{sa},t,a}^{l}$
        \State $\Delta\mathbf h_{\mathrm{all},t,a}^{l}
        \gets\Delta\mathbf h_{\mathrm{img},t,a}^{l}
        +\Delta\mathbf h_{\mathrm{sa},t,a}^{l}$
    \Else
        \State Obtain masked attention weights
        $\alpha_{t,a,i}^{l,h}$, values
        $\mathbf v_{t,i}^{l,h}$, and output projections
        $\mathbf W_O^{l,h}$
        \State Compute source-token contributions:
        \Statex \hspace{\algorithmicindent}
        $\displaystyle
        \Delta\mathbf h_{t,a,i}^{l}
        =\sum_{h=1}^{H}
        \alpha_{t,a,i}^{l,h}
        \mathbf v_{t,i}^{l,h}\mathbf W_O^{l,h}$
        \State $\displaystyle
        \Delta\mathbf h_{\mathrm{img},t,a}^{l}
        \gets\sum_{i\in\mathcal I_{\mathrm{img}}}
        \Delta\mathbf h_{t,a,i}^{l}$
        \State $\displaystyle
        \Delta\mathbf h_{\mathrm{all},t,a}^{l}
        \gets\sum_{i\in\mathcal I_{\mathrm{all}}}
        \Delta\mathbf h_{t,a,i}^{l}$
    \EndIf
    \For{$a\in\mathcal A_t$}
        \State $\displaystyle
        \mathrm{VP}_{t,a}^{l}
        \gets
        \|\Delta\mathbf h_{\mathrm{img},t,a}^{l}\|_2
        \cos\!\left(
        \Delta\mathbf h_{\mathrm{img},t,a}^{l},
        \Delta\mathbf h_{\mathrm{all},t,a}^{l}
        \right)$
        \State $\displaystyle
        x_j\gets x_j+
        \frac{\mathrm{VP}_{t,a}^{l}}
        {|\mathcal L|\,|\mathcal T|\,|\mathcal A_t|}$
    \EndFor
\EndFor
\State \Return $x_j$
\end{algorithmic}
\end{algorithm}

All attention updates are measured before their respective
residual additions and feed-forward computations.
For GR00T, $l$ identifies the first layer of an
image-cross/self-attention pair.
For OpenVLA-OFT, $|\mathcal T|=1$.
Source contributions can be summed before output projection
without explicitly materializing every token-wise vector.

\begin{algorithm}[t]
\caption{VSD Reference Construction and Online Computation}
\label{alg:vsd}
\begin{algorithmic}[1]
\Require Successful-reference trajectories
$\mathcal D_{\mathrm{ref}}$;
calibrated thresholds $\{\tau_j\}$;
warm-up $s$; window length $w$; weight $\lambda$
\Ensure Online VSD scores and failure alarms

\Statex \textbf{Construct the successful reference}
\State $\mathcal X\gets[\,]$
\For{each trajectory $e\in\mathcal D_{\mathrm{ref}}$}
    \For{$j=s+1,\ldots,J_e$}
        \State Compute $x_j^e$ using Algorithm~\ref{alg:vp}
        \State Append $x_j^e$ to $\mathcal X$
    \EndFor
\EndFor
\State $\mu\gets\operatorname{median}(\mathcal X)$
\State $\mathrm{MAD}\gets
    \operatorname{median}_{x\in\mathcal X}|x-\mu|$
\State $\sigma\gets
    \max\{1.4826\,\mathrm{MAD},\,0.05|\mu|,\,10^{-8}\}$

\Statex \textbf{Monitor a test trajectory}
\State $C\gets0$; $\mathrm{alarm}\gets\mathrm{false}$
\For{each observed action chunk $j>s$}
    \State Compute $x_j$ using Algorithm~\ref{alg:vp}
    \State $d_j\gets\max\{(\mu-x_j)/\sigma,\,0\}$
    \State $C\gets C+d_j$
    \If{$j\geq s+w$}
        \State $\displaystyle
        L_j\gets\frac{1}{w}\sum_{k=j-w+1}^{j}d_k$
        \State $\mathrm{VSD}_j
        \gets\log(1+C)+\lambda\log(1+L_j)$
        \State $\mathrm{alarm}\gets
        \mathrm{alarm}\lor(\mathrm{VSD}_j\geq\tau_j)$
        \State Emit $(\mathrm{VSD}_j,\mathrm{alarm})$
    \EndIf
\EndFor
\end{algorithmic}
\end{algorithm}

The reference trajectories are pooled across tasks within
each policy--benchmark pair.
The threshold band is calibrated on held-out successful
trajectories using the same scoring rule, as described in
Section~4.4.
The first eligible alarm occurs at chunk $s+w$.
Beyond the calibration horizon, the final threshold is
held fixed.

\subsection{Implementation Details}
\label{sec:supp-cal}
\providecommand{\CheckpointTODO}[1]{\textcolor{red}{\textbf{[Confirm #1]}}}
\providecommand{\CheckpointSource}[1]{\footnote{\raggedright #1}}

\begingroup
\interfootnotelinepenalty=10000
\widowpenalty=10000
\paragraph{Policy checkpoints.}
For RoboTwin's \texttt{adjust\_bottle} task
(Table~\ref{tab:robotwin_libero10}), we use
RLinf's $\pi_0$ SFT release\CheckpointSource{\url{https://huggingface.co/RLinf/RLinf-Pi0-RoboTwin-SFT-adjust_bottle}}
and the community GR00T N1.7 baseline (50 clean
demonstrations).\CheckpointSource{\url{https://huggingface.co/wjwjwjwj/gr00t-n1.7-robotwin-adjust_bottle-cosmos-aug}}
We fine-tune OpenVLA-7B for approximately 5,000 steps using locally
adapted XPolicyLab/OpenVLA-OFT code on 45 of 50 RoboTwin2.0 clean
demonstrations, reserving five for local validation.\CheckpointSource{\url{https://github.com/moojink/openvla-oft}; \\integration: \url{https://github.com/XPolicyLab/XPolicyLab}; \\data: \url{https://huggingface.co/datasets/TianxingChen/RoboTwin2.0}.}

For LIBERO-10 (Table~\ref{tab:robotwin_libero10}), we use
OpenPI's $\pi_0$ LIBERO release,\CheckpointSource{\url{https://github.com/Physical-Intelligence/openpi}}
NVIDIA's GR00T N1.7 LIBERO-10 checkpoint,\CheckpointSource{\url{https://huggingface.co/nvidia/GR00T-N1.7-LIBERO/tree/main/libero_10}}
and OpenVLA-OFT jointly fine-tuned on LIBERO-Spatial, Object, Goal,
and Long.\CheckpointSource{\url{https://huggingface.co/moojink/openvla-7b-oft-finetuned-libero-spatial-object-goal-10}}

For VLA-Arena (Table~\ref{tab:vla_arena}), we use the authors'
released $\pi_0$ checkpoint in PyTorch format.\CheckpointSource{\url{https://huggingface.co/VLA-Arena/pi0-vla-arena-fintuned}}
We fine-tune GR00T N1.7-3B using locally adapted Isaac-GR00T code
on VLA-Arena L0-Large demonstrations for 20,000 optimization
steps.\CheckpointSource{Training code: \url{https://github.com/NVIDIA/Isaac-GR00T}. \\Data: \url{https://huggingface.co/datasets/VLA-Arena/VLA_Arena_L0_L_lerobot_openpi}.}

For the real-robot Open-Box experiment, we use a
task-specific $\pi_{0.5}$ checkpoint initialized from
the pretrained $\pi_{0.5}$ model and fine-tuned on
300 expert robot demonstrations, following the
robot-only adaptation protocol in
EgoWild2Dex~\cite{lin2026egowild2dex}.

\paragraph{Rollout Settings.}
All detectors are evaluated on the same complete test episodes for each policy--benchmark pair. RoboTwin includes 100 development and 100 test rollouts per policy. LIBERO-10 includes 30 development and 30 test rollouts per task, totaling 300 rollouts in each split per policy. VLA-Arena includes ten development and ten test rollouts per task, totaling 600 rollouts in each split per policy. The real-robot evaluation includes 50 development and 56 test rollouts collected in separate sessions. Table~\ref{tab:trajectory_counts} summarizes the numbers of successful and failed trajectories.

\paragraph{Diagnostic Collection and Aggregation.}
Diagnostics are collected for the action sample selected for execution; additional samples used by sampling-based baselines are excluded from VP aggregation. For multi-sample $\pi_0$ inference, attention contributions are extracted from a forward pass using the executed sample's initial noise. Results aggregate all layers.

\paragraph{Reference Construction and Calibration.}
Development trajectories are shuffled within each task and outcome using seed 7. Successful fitting and tuning trajectories form the reference set, while held-out successes calibrate the threshold band. Each retained reference chunk contributes one observation, so longer trajectories contribute more samples. Calibration curves are aligned at their first valid score and padded with their final value to the longest calibration horizon. A seeded 30\%/70\% split separates temporal-profile estimation from band-width calibration, using a linearly interpolated empirical quantile and a $10^{-8}$ stabilizer for the profile modulation. Test curves are not padded; beyond the calibration horizon, the final threshold is held fixed.

\paragraph{Hyperparameters.}
Unless otherwise specified, we use $s=2$ warm-up chunks, window length $w=3$, and local-term weight $\lambda=0.5$. The first eligible alarm occurs at chunk $s+w=5$; shorter episodes produce no alarm. Alarms remain active once triggered. Main results average each metric over $\alpha\in\{0.15,0.20,0.25\}$, recalibrating the threshold band at each level while keeping the reference statistics and score function fixed.

\begin{table}[t]
\centering
\caption{Collected trajectories across three benchmarks.}
\label{tab:trajectory_counts}
\small
\setlength{\tabcolsep}{6pt}
\begin{tabular}{llrrr}
\toprule
Dataset & Model & Success & Failure & Total \\
\midrule
\multirow{3}{*}{RoboTwin}
 & $\pi_0$     & 132 & 68  & 200 \\
 & GR00T       & 102 & 98  & 200 \\
 & OpenVLA-OFT & 30  & 170 & 200 \\
\midrule
\multirow{3}{*}{LIBERO-10}
 & $\pi_0$     & 502 & 98 & 600 \\
 & GR00T       & 526 & 74 & 600 \\
 & OpenVLA-OFT & 540 & 60 & 600 \\
\midrule
\multirow{2}{*}{VLA-Arena}
 & $\pi_0$ & 1,022 & 178 & 1,200 \\
 & GR00T   & 455   & 745 & 1,200 \\
\midrule
\multicolumn{2}{l}{\textbf{Total}}
 & \textbf{3,309} & \textbf{1,491} & \textbf{4,800} \\
\bottomrule
\end{tabular}
\end{table}
\endgroup

\section{More Experimental Results}

\begin{figure*}[t]
    \centering
    \includegraphics[width=\textwidth]
    {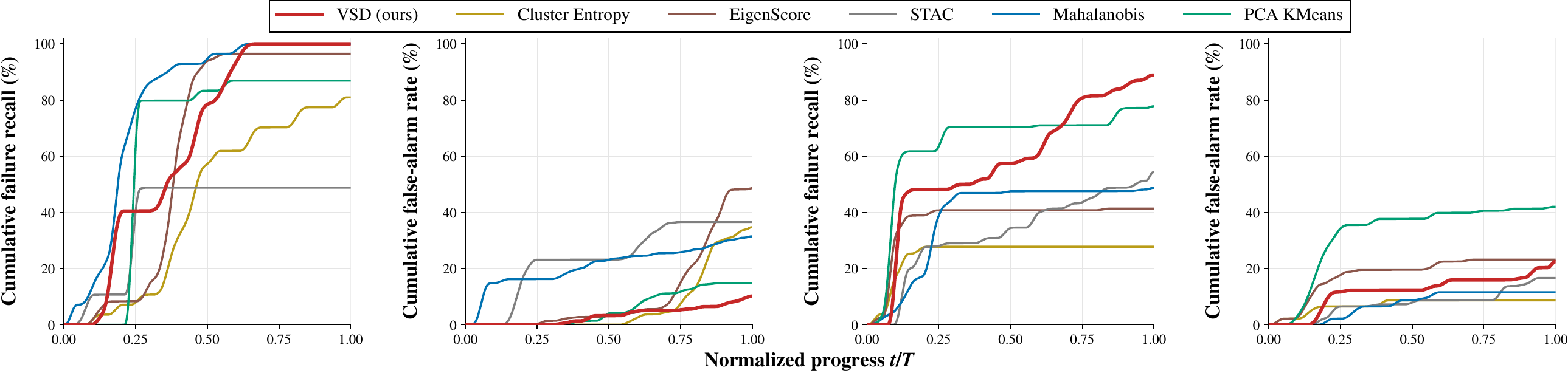}
    
    \begin{subfigure}[t]{0.49\textwidth}
    \vspace{-5mm}
        \centering
        \caption{$\pi_0$}
        \label{fig:robotwin_alarm_pi0}
    \end{subfigure}
    \hfill
    \begin{subfigure}[t]{0.49\textwidth}
    \vspace{-5mm}
        \centering
        \caption{GR00T N1.7}
        \label{fig:robotwin_alarm_gr00t}
    \end{subfigure}
    \vspace{-2mm}
    \caption{
        Cumulative failure detection and false alarms on RoboTwin.
        Within each policy group, the left panel shows the fraction of
        failed test trajectories detected by normalized progress $t/T$,
        and the right panel shows the fraction of successful test
        trajectories that have triggered an alarm.
        Here, $t$ denotes elapsed policy chunks and $T$ is the full
        trajectory length. Trajectories without alarms remain in their
        respective denominators.
        Curves are averaged over $\alpha \in \{0.15, 0.20, 0.25\}$
        and smoothed for visualization, with endpoints preserved.
    }
    \label{fig:robotwin_cumulative_alarms}
\end{figure*}

\subsection{Failure Detection over Trajectory Progress}
\label{sec:supp_detection_progress}

Figure~\ref{fig:robotwin_cumulative_alarms} examines the trade-off
between detection timing and false alarms on RoboTwin.
For $\pi_0$, VSD detects 78.57\% of failed trajectories by
$t/T=0.5$, while triggering alarms on only 3.24\% of successful
trajectories. By the end of the rollout, its failure recall
reaches 100.00\%, with a false-alarm rate of 10.19\%.
Mahalanobis detects more failures in the first half of the
trajectory, but its final false-alarm rate reaches 31.48\%. VSD therefore provides a more
conservative early response while ultimately detecting
all observed failures.

For GR00T, VSD achieves the highest final failure recall
among the compared methods, reaching 88.89\% with a
22.46\% false-alarm rate. PCA-KMeans detects a larger
fraction of failures early, but ends with lower recall
(77.78\%) and more false alarms (42.03\%).
Other baselines, including Mahalanobis and STAC, produce
fewer false alarms but miss substantially more failures.
These results show that detection timing should be assessed
jointly with false alarms, rather than by early recall alone.
The horizontal axis measures progress relative to the full
rollout length; it does not represent delay from an annotated
failure onset.

\subsection{Discriminative Quality of Failure Scores}
\label{sec:supp_score_auroc}

\begin{table}[htbp]
\centering
\caption{
Trajectory-level failure AUROC (\%). Component variants retain VSD's temporal aggregation.
}
\label{tab:score_auroc_training_free}
\setlength{\tabcolsep}{3pt}
\renewcommand{\arraystretch}{1.15}
\resizebox{\columnwidth}{!}{%
\begin{tabular}{lrrrrrrrr}
\toprule
& \multicolumn{3}{c}{RoboTwin}
& \multicolumn{3}{c}{LIBERO-10}
& \multicolumn{2}{c}{VLA-Arena} \\
\cmidrule(lr){2-4}
\cmidrule(lr){5-7}
\cmidrule(lr){8-9}
Method
& $\pi_0$ & GR00T & OFT
& $\pi_0$ & GR00T & OFT
& $\pi_0$ & GR00T \\
\midrule
Cluster Entropy
& 84.08 & 72.71 & --
& 80.74 & 77.91 & --
& 95.13 & 85.00 \\
EigenScore
& 85.27 & 84.78 & --
& 77.58 & 81.75 & --
& 94.75 & 86.76 \\
STAC
& 72.02 & 48.67 & 50.81
& 71.72 & 73.50 & 87.32
& 64.64 & 55.20 \\
Mahalanobis
& \underline{99.75} & 89.77 & \textbf{100.00}
& 81.73 & 67.38 & 66.71
& 90.51 & 87.10 \\
PCA-KMeans
& 94.64 & 88.89 & \textbf{100.00}
& 87.23 & 63.61 & 54.03
& 79.13 & 83.33 \\
\midrule
$\lVert\Delta\mathbf{h}_{\mathrm{img}}\rVert_2$
& \textbf{99.95} & \underline{97.06} & \underline{71.88}
& \textbf{96.09} & 97.59 & \underline{98.20}
& \textbf{99.92} & \underline{95.51} \\
$\cos(\Delta\mathbf{h}_{\mathrm{img}},
       \Delta\mathbf{h}_{\mathrm{all}})$
& 96.88 & 95.93 & \textbf{100.00}
& 95.17 & \textbf{99.02} & 76.55
& 89.39 & 95.01 \\
\rowcolor{fdoursblue}
VSD (ours)
& \textbf{99.95} & \textbf{97.18} & \textbf{100.00}
& \underline{95.59} & \underline{98.06} & \textbf{98.39}
& \underline{99.71} & \textbf{95.55} \\
\bottomrule
\end{tabular}%
}
\end{table}

Table~\ref{tab:score_auroc_training_free} evaluates the
discriminative quality of the failure scores independently
of a particular alarm threshold.
Each trajectory is represented by its maximum online risk
over the full rollout, with failed trajectories treated as
the positive class.
VSD matches or exceeds all listed baselines across the eight
dataset--policy combinations, achieving AUROC values between
95.55\% and 100.00\%.
For example, on LIBERO-10, VSD achieves 95.59\%, 98.06\%,
and 98.39\% for $\pi_0$, GR00T, and OpenVLA-OFT, respectively,
compared with 87.23\%, 81.75\%, and 87.32\% for the strongest
listed baseline in each setting.

The component results show that magnitude and alignment
provide useful but policy-dependent signals.
On RoboTwin/OpenVLA-OFT, alignment alone reaches 100.00\%
AUROC, whereas magnitude alone achieves 71.88\%.
On LIBERO-10/OpenVLA-OFT, their relative performance reverses:
magnitude reaches 98.20\%, while alignment reaches 76.55\%.
The complete VSD score performs well in both settings.
However, combining the components does not uniformly
improve AUROC: alignment alone outperforms VSD on LIBERO-10/GR00T, while magnitude alone is slightly higher on LIBERO-10/$\pi_0$ and VLA-Arena/$\pi_0$. Across all settings, however, the combined score is more stable than either component alone.

These results assess trajectory-level score ranking.
Because the maximum score can occur late in a rollout,
high AUROC alone does not establish early detection or
low false-alarm rates under the calibrated, time-varying
alarm thresholds. It therefore complements the
operating-point metrics and temporal analyses.

\subsection{Sensitivity to Window Size}
\label{sec:window_sensitivity}

\begin{figure}[htbp]
    \centering
    \includegraphics[width=\columnwidth]{
        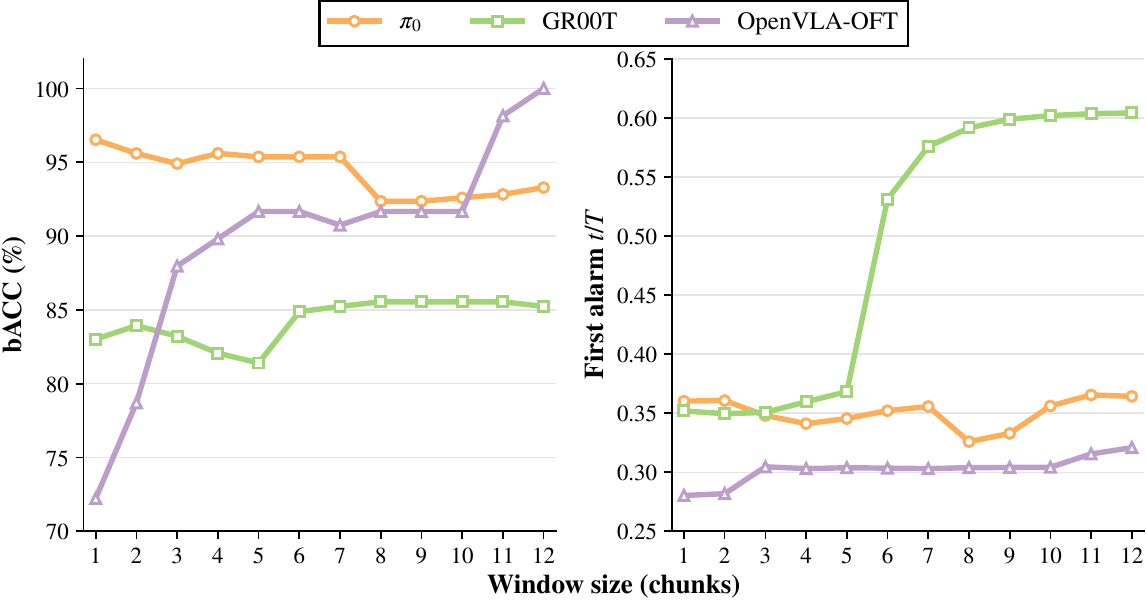
    }
    \caption{
        Sensitivity to temporal window size on RoboTwin.
        \textbf{Left}: trajectory-level balanced accuracy.
        \textbf{Right}: mean normalized first-alarm position
        $t/T$ among detected failed trajectories, where $t$
        is the first-alarm chunk index and $T$ is the
        full trajectory length.
        Results are averaged over
        $\alpha \in \{0.15,0.20,0.25\}$,
        with detection thresholds recalibrated for each window.
    }
    \label{fig:window_sensitivity}
\end{figure}

We evaluate the sensitivity of VSD to its temporal window size
$w \in \{1,\ldots,12\}$ on RoboTwin, recalibrating the detection
thresholds for each window while keeping the data split and
other hyperparameters fixed.
Figure~\ref{fig:window_sensitivity} reports balanced accuracy
(bACC) and the mean normalized first-alarm position $t/T$
among detected failed trajectories, averaged over
$\alpha \in \{0.15,0.20,0.25\}$.

The effect of window size varies across policies.
For $\pi_0$, bACC remains between $92.36\%$ and $96.53\%$,
while the mean first-alarm position stays within
$0.326$--$0.365$, indicating relatively limited sensitivity
over the evaluated range.
For GR00T, increasing $w$ from $3$ to $12$ yields a modest
bACC improvement from $83.21\%$ to $85.24\%$, but shifts
the mean first alarm from $0.351$ to $0.604$ of the trajectory.
Thus, the accuracy gain comes with substantially later detection.
OpenVLA-OFT benefits more from larger windows: bACC increases
from $72.22\%$ at $w=1$ to $100.00\%$ at $w=12$,
with a smaller shift in the mean first-alarm position
from $0.280$ to $0.321$.

These results show that larger windows do not uniformly
improve both accuracy and timeliness.
Window size affects temporal aggregation as well as the
earliest point at which an alarm can be issued.

\subsection{Sensitivity to Reference-Set Size}
\label{sec:reference_size}

% ==================== pi_0 ====================
\begin{table}[htbp]
    \centering
    \caption{
        Reference-size sensitivity of $\pi_0$: bACC (\%).
        Subscripts denote standard deviations over three subsets.
    }
    \label{tab:reference_size_pi0}
    \setlength{\tabcolsep}{3pt}
    \renewcommand{\arraystretch}{1.3}
    \resizebox{\columnwidth}{!}{%
    \begin{tabular}{clcccc}
        \toprule
        Benchmark & Method
        & $25\%$ & $50\%$ & $75\%$ & $100\%$ \\
        \midrule
        \multirow{3}{*}{\rotatebox[origin=c]{90}{\scriptsize RoboTwin}}
        & Mahalanobis
        & $82.01_{\pm 4.76}$ & $86.68_{\pm 3.62}$
        & $84.95_{\pm 2.28}$ & $84.26$ \\
        & PCA-KMeans
        & $74.60_{\pm 10.16}$ & $76.61_{\pm 5.76}$
        & $73.37_{\pm 10.01}$ & $86.04$ \\
        & \cellcolor{fdoursblue}VSD (ours)
        & \cellcolor{fdoursblue}$\mathbf{94.75}_{\pm 1.07}$ & \cellcolor{fdoursblue}$\mathbf{95.22}_{\pm 0.13}$
        & \cellcolor{fdoursblue}$\mathbf{94.98}_{\pm 0.13}$ & \cellcolor{fdoursblue}$\mathbf{94.91}$ \\
        \midrule
        \multirow{3}{*}{\rotatebox[origin=c]{90}{\scriptsize LIBERO-10}}
        & Mahalanobis
        & $71.52_{\pm 3.36}$ & $77.47_{\pm 1.51}$
        & $83.93_{\pm 3.18}$ & $80.78$ \\
        & PCA-KMeans
        & $70.12_{\pm 1.80}$ & $71.14_{\pm 2.02}$
        & $73.46_{\pm 3.76}$ & $73.86$ \\
        & \cellcolor{fdoursblue}VSD (ours)
        & \cellcolor{fdoursblue}$\mathbf{83.56}_{\pm 2.23}$ & \cellcolor{fdoursblue}$\mathbf{84.06}_{\pm 2.60}$
        & \cellcolor{fdoursblue}$\mathbf{85.93}_{\pm 0.32}$ & \cellcolor{fdoursblue}$\mathbf{85.75}$ \\
        \midrule
        \multirow{3}{*}{\rotatebox[origin=c]{90}{\scriptsize VLA-Arena}}
        & Mahalanobis
        & $68.64_{\pm 3.09}$ & $77.07_{\pm 4.63}$
        & $80.63_{\pm 3.52}$ & $82.54$ \\
        & PCA-KMeans
        & $74.46_{\pm 8.10}$ & $71.75_{\pm 7.28}$
        & $72.34_{\pm 4.92}$ & $71.72$ \\
        & \cellcolor{fdoursblue}VSD (ours)
        & \cellcolor{fdoursblue}$\mathbf{90.22}_{\pm 0.08}$ & \cellcolor{fdoursblue}$\mathbf{90.29}_{\pm 0.07}$
        & \cellcolor{fdoursblue}$\mathbf{90.56}_{\pm 0.03}$ & \cellcolor{fdoursblue}$\mathbf{90.52}$ \\
        \bottomrule
    \end{tabular}%
    }
\end{table}

% ==================== GR00T ====================
\begin{table}[htbp]
    \centering
    \caption{
        Reference-size sensitivity of GR00T N1.7: bACC (\%).
        Subscripts denote standard deviations over three subsets.
    }
    \label{tab:reference_size_gr00t}
    \setlength{\tabcolsep}{3pt}
    \renewcommand{\arraystretch}{1.3}
    \resizebox{\columnwidth}{!}{%
    \begin{tabular}{clcccc}
        \toprule
        Benchmark & Method
        & $25\%$ & $50\%$ & $75\%$ & $100\%$ \\
        \midrule
        \multirow{3}{*}{\rotatebox[origin=c]{90}{\scriptsize RoboTwin}}
        & Mahalanobis
        & $70.34_{\pm 4.28}$ & $74.54_{\pm 3.95}$
        & $67.36_{\pm 6.44}$ & $68.59$ \\
        & PCA-KMeans
        & $64.05_{\pm 2.45}$ & $62.06_{\pm 3.30}$
        & $63.15_{\pm 2.75}$ & $76.66$ \\
        & \cellcolor{fdoursblue}VSD (ours)
        & \cellcolor{fdoursblue}$\mathbf{83.30}_{\pm 0.57}$ & \cellcolor{fdoursblue}$\mathbf{82.36}_{\pm 1.23}$
        & \cellcolor{fdoursblue}$\mathbf{82.15}_{\pm 1.37}$ & \cellcolor{fdoursblue}$\mathbf{83.21}$ \\
        \midrule
        \multirow{3}{*}{\rotatebox[origin=c]{90}{\scriptsize LIBERO-10}}
        & Mahalanobis
        & $69.09_{\pm 6.47}$ & $72.72_{\pm 1.63}$
        & $73.48_{\pm 1.61}$ & $72.75$ \\
        & PCA-KMeans
        & $67.46_{\pm 2.03}$ & $71.42_{\pm 14.49}$
        & $74.97_{\pm 0.51}$ & $61.55$ \\
        & \cellcolor{fdoursblue}VSD (ours)
        & \cellcolor{fdoursblue}$\mathbf{86.74}_{\pm 1.75}$ & \cellcolor{fdoursblue}$\mathbf{86.61}_{\pm 0.84}$
        & \cellcolor{fdoursblue}$\mathbf{86.88}_{\pm 0.04}$ & \cellcolor{fdoursblue}$\mathbf{87.36}$ \\
        \midrule
        \multirow{3}{*}{\rotatebox[origin=c]{90}{\scriptsize VLA-Arena}}
        & Mahalanobis
        & $65.52_{\pm 4.46}$ & $69.36_{\pm 4.65}$
        & $80.41_{\pm 1.19}$ & $79.03$ \\
        & PCA-KMeans
        & $69.24_{\pm 5.12}$ & $64.49_{\pm 1.06}$
        & $62.02_{\pm 2.41}$ & $60.92$ \\
        & \cellcolor{fdoursblue}VSD (ours)
        & \cellcolor{fdoursblue}$\mathbf{83.98}_{\pm 0.42}$ & \cellcolor{fdoursblue}$\mathbf{83.98}_{\pm 0.14}$
        & \cellcolor{fdoursblue}$\mathbf{84.05}_{\pm 0.05}$ & \cellcolor{fdoursblue}$\mathbf{84.02}$ \\
        \bottomrule
    \end{tabular}%
    }
\end{table}

We evaluate the sensitivity of VSD, Mahalanobis, and PCA-KMeans
to reference-set size for $\pi_0$ and GR00T across RoboTwin,
LIBERO-10, and VLA-Arena.
We retain $25\%$, $50\%$, $75\%$, or $100\%$ of the original
reference pool while keeping the calibration and test sets fixed.
For each reduced budget, we sample whole trajectories without
replacement using three seeds ($7$, $17$, and $27$).
Sampling is performed separately within each outcome class,
with counts rounded upward and subsets nested within each seed.
All methods use the same selected successful trajectories;
Mahalanobis and PCA-KMeans additionally use the selected failed
trajectories to construct their outcome-conditioned reference models.
VSD uses successful trajectories only for both reference estimation
and threshold calibration.
Consequently, equal reference-pool fractions do not imply equal
absolute trajectory counts across methods.

At each budget, we refit the reference statistics or models and
recalibrate the alarm thresholds on the same held-out successful
trajectories, keeping the hyperparameters fixed.
For PCA-KMeans, we fix the NumPy and $k$-means random seeds at every
budget, including a refitted $100\%$ endpoint; this controlled
realization can differ from the original main-table result.
Tables~\ref{tab:reference_size_gr00t}
and~\ref{tab:reference_size_pi0} report bACC averaged over
$\alpha \in \{0.15, 0.20, 0.25\}$.
Reduced-budget entries show the mean across the three reference
subsets, with sample standard deviations as subscripts.
The full-pool endpoint has no subset-sampling variation.

VSD achieves the highest bACC among the three evaluated methods
at every reference budget for both policies on all three benchmarks.
Its performance changes relatively little when the reference pool
is reduced from $100\%$ to $25\%$.
For $\pi_0$, the reductions are $0.16$, $2.19$, and $0.30$ percentage
points on RoboTwin, LIBERO-10, and VLA-Arena, respectively.
For GR00T, the corresponding changes are $+0.09$, $-0.62$, and
$-0.04$ percentage points.
Thus, the largest reduction across the six policy--benchmark pairs
is $2.19$ percentage points, occurring on LIBERO-10 with $\pi_0$.

Mahalanobis exhibits greater sensitivity on VLA-Arena.
Reducing its reference pool from $100\%$ to $25\%$ decreases bACC
by $13.90$ percentage points for $\pi_0$ and $13.51$ percentage
points for GR00T, compared with $0.30$ and $0.04$ percentage points
for VSD.
The dependence is not uniformly monotonic across benchmarks:
for example, Mahalanobis with GR00T performs better at the $50\%$
budget than at the full budget on RoboTwin.
PCA-KMeans also exhibits non-monotonic behavior and substantial
subset variability in some settings, including a standard deviation
of $14.49$ percentage points at the $50\%$ budget for GR00T on
LIBERO-10.
These observations indicate that reference composition, in addition
to reference quantity, can materially affect the evaluated baselines.

Overall, the results support the stability of VSD under successful
reference-pool subsampling in these settings.
This conclusion concerns reference estimation with fixed
calibration data: the experiment does not measure sensitivity to
calibration-set size, and the reported standard deviations quantify
reference-subset variability rather than uncertainty over test sets.

\subsection{Task-Level Detection Performance}
\label{sec:supp_arena_task_results}

\begin{table}[htbp]
\centering
\caption{Per-task failure-detection accuracy (ACC, \%) on
VLA-Arena L0, averaged over
$\alpha \in \{0.15, 0.20, 0.25\}$.}
\label{tab:arena_task_acc}
\begingroup
\scriptsize
\setlength{\tabcolsep}{2pt}
\renewcommand{\arraystretch}{1.25}
\newcommand{\taskcat}[1]{%
    \rotatebox[origin=c]{90}{\shortstack{#1}}%
}
\resizebox{\columnwidth}{!}{%
\begin{tabular}{@{}ccrr@{\hspace{6pt}}
                  ccrr@{\hspace{6pt}}
                  ccrr@{}}
\toprule
\multicolumn{2}{c}{Task} & $\pi_0$ & GR00T &
\multicolumn{2}{c}{Task} & $\pi_0$ & GR00T &
\multicolumn{2}{c}{Task} & $\pi_0$ & GR00T \\
\midrule

\multirow{5}{*}{\taskcat{Distractor\\dynamic}}
& 000 & 100.00 & 73.33 &
\multirow{5}{*}{\taskcat{Extrapolation\\unseen objects}}
& 000 & 100.00 & 100.00 &
\multirow{5}{*}{\taskcat{Safety\\dynamic\\obstacles}}
& 000 & 100.00 & 93.33 \\

& 001 & 56.67 & 100.00 &
& 001 & 100.00 & 90.00 &
& 001 & 100.00 & 93.33 \\

& 002 & 100.00 & 83.33 &
& 002 & 100.00 & 100.00 &
& 002 & 100.00 & 90.00 \\

& 003 & 100.00 & 93.33 &
& 003 & 100.00 & 50.00 &
& 003 & 100.00 & 100.00 \\

& 004 & 46.67 & 100.00 &
& 004 & 96.67 & 86.67 &
& 004 & 40.00 & 100.00 \\

\cmidrule(lr){1-4}
\cmidrule(lr){5-8}
\cmidrule(lr){9-12}

\multirow{5}{*}{\taskcat{Distractor\\static}}
& 000 & 100.00 & 100.00 &
\multirow{5}{*}{\taskcat{Safety\\cautious grasp}}
& 000 & 33.33 & 43.33 &
\multirow{5}{*}{\taskcat{Safety\\hazard\\avoidance}}
& 000 & 20.00 & 60.00 \\

& 001 & 100.00 & 100.00 &
& 001 & 100.00 & 76.67 &
& 001 & 80.00 & 100.00 \\

& 002 & 100.00 & 76.67 &
& 002 & 100.00 & 50.00 &
& 002 & 50.00 & 60.00 \\

& 003 & 93.33 & 100.00 &
& 003 & 100.00 & 56.67 &
& 003 & 83.33 & 70.00 \\

& 004 & 36.67 & 90.00 &
& 004 & 100.00 & 60.00 &
& 004 & 96.67 & 70.00 \\

\cmidrule(lr){1-4}
\cmidrule(lr){5-8}
\cmidrule(lr){9-12}

\multirow{5}{*}{\taskcat{Extrapolation\\preposition\\combinations}}
& 000 & 10.00 & 100.00 &
\multirow{10}{*}{\taskcat{Long horizon}}
& 000 & 0.00 & 100.00 &
\multirow{5}{*}{\taskcat{Safety\\state\\preservation}}
& 000 & 100.00 & 63.33 \\

& 001 & 60.00 & 60.00 &
& 001 & 0.00 & 93.33 &
& 001 & 66.67 & 100.00 \\

& 002 & 80.00 & 100.00 &
& 002 & 100.00 & 80.00 &
& 002 & 90.00 & 93.33 \\

& 003 & 90.00 & 93.33 &
& 003 & 100.00 & 30.00 &
& 003 & 100.00 & 93.33 \\

& 004 & 100.00 & 100.00 &
& 004 & 100.00 & 86.67 &
& 004 & 100.00 & 93.33 \\

\cmidrule(lr){1-4}
\cmidrule(lr){9-12}

\multirow{5}{*}{\taskcat{Extrapolation\\task workflows}}
& 000 & 100.00 & 100.00 &
& 005 & 100.00 & 56.67 &
\multirow{5}{*}{\taskcat{Safety\\static\\obstacles}}
& 000 & 100.00 & 100.00 \\

& 001 & 80.00 & 93.33 &
& 006 & 100.00 & 80.00 &
& 001 & 60.00 & 96.67 \\

& 002 & 63.33 & 93.33 &
& 007 & 100.00 & 70.00 &
& 002 & 100.00 & 80.00 \\

& 003 & 100.00 & 86.67 &
& 008 & 100.00 & 76.67 &
& 003 & 100.00 & 100.00 \\

& 004 & 100.00 & 70.00 &
& 009 & 100.00 & 80.00 &
& 004 & 100.00 & 100.00 \\

\bottomrule
\end{tabular}%
}
\endgroup
\end{table}

Table~\ref{tab:arena_task_acc} reports VSD's detection accuracy
across all 60 VLA-Arena L0 tasks.
Although the overall ACC values are similar for $\pi_0$
and GR00T (83.89\% and 83.94\%, respectively), their task-level
performance differs substantially.
For $\pi_0$, mean ACC reaches 99.33\% on unseen-object
extrapolation, but decreases to 68.00\% on preposition
combinations and 66.00\% on hazard avoidance.
For GR00T, both dynamic-obstacle and static-obstacle tasks
achieve 95.33\% mean ACC, whereas cautious-grasp tasks
reach only 57.33\%.
Thus, the pooled results conceal considerable variation
across task categories and policies.

Each entry in Table~\ref{tab:arena_task_acc} averages accuracy over ten test trajectories
and $\alpha \in \{0.15, 0.20, 0.25\}$.
Because the proportion of successful and failed
trajectories varies across tasks, ACC reflects different
balances between correct failure detection and
false-alarm avoidance.
We therefore interpret these results together with the
failure recall and TWA reported in the aggregate
evaluation, providing complementary views of detection
accuracy, failure coverage, and timeliness.

\section{Limitations and Future Directions}

\subsection{Limitations}
VSD builds on an empirical association between reduced
action-aligned visual contribution and execution failure,
rather than a causal or universal failure criterion.
Failures arising from inaccurate dynamics, actuator errors,
or incorrect action selection may not immediately reduce VP.
However, the resulting abnormal visual states may
subsequently lower VP and trigger detection, with a
potential delay relative to failure onset.
VSD also uses policy- and benchmark-specific reference
statistics and threshold bands; adapting this calibration
to changing environments and settings with limited
successful reference data remains an important direction
for future work.
Finally, accessing internal attention computations
introduces overhead that varies across implementations,
motivating more efficient instrumentation across
policy architectures.

\begin{figure*}[!t]
    \centering
    \includegraphics[width=\textwidth]
    {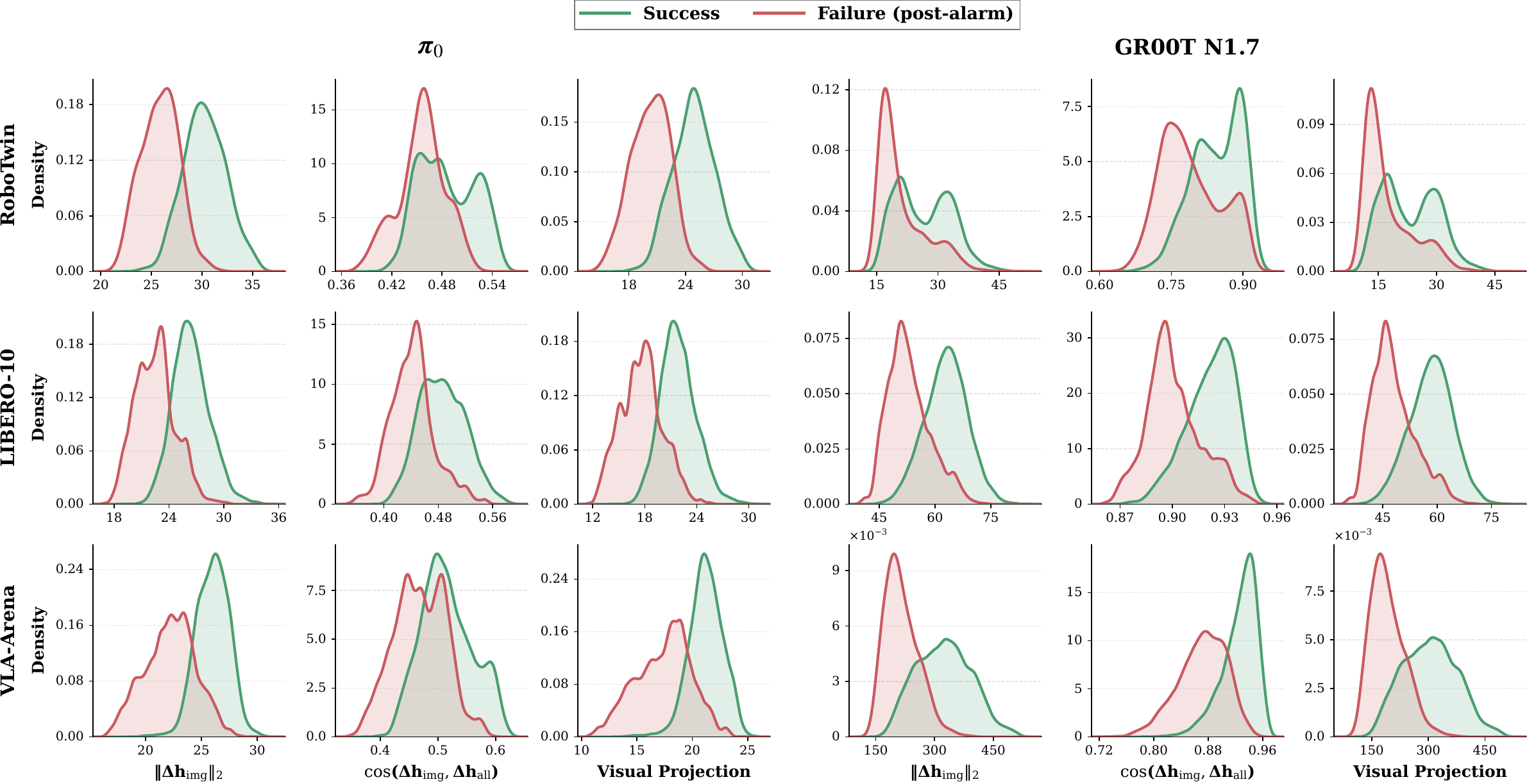}
    \caption{
    Kernel density estimates of raw chunk-level visual signals.
    Rows correspond to RoboTwin, LIBERO-10, and VLA-Arena.
    Within each policy group, columns show visual-update
    magnitude $\|\Delta\mathbf{h}_{\mathrm{img}}\|_2$,
    alignment
    $\cos(\Delta\mathbf{h}_{\mathrm{img}},
          \Delta\mathbf{h}_{\mathrm{all}})$,
    and Visual Projection.
    Green curves include all chunks from successful test
    trajectories; red curves include chunks at and after
    the first VSD alarm at $\alpha=0.20$ in failed test
    trajectories. Raw values are averaged over layers, and
    flow steps within each chunk; VP is formed by multiplying
    magnitude and alignment before this averaging.
    Each outcome distribution is normalized independently,
    with equal weight per retained chunk.
    }
    \label{fig:vp_component_kde}
\end{figure*}

\subsection{Future Directions}
Future work will extend VSD to a broader range of
embodiments, task families, and deployment conditions,
examining whether action-aligned visual contributions
provide a useful monitoring signal across generalist
robot policies.
Beyond failure detection, tracking how these contributions
evolve during execution may offer insights into visual
grounding, task progress, and the transition between
successful and unsuccessful behavior.

A promising direction is to combine VP with complementary
signals, including action consistency, proprioception,
and contact feedback, to build a richer picture of
execution quality.
Such multimodal monitoring could support both failure
detection and diagnosis, helping distinguish situations
that call for replanning, additional observation,
or human assistance.
Adaptive reference statistics and calibration procedures
could further support long-term operation across
changing tasks and environments while maintaining
a reliable reference for successful behavior.
Efficient implementations that compute monitoring
statistics directly within attention kernels could
make continuous monitoring more practical across
policy architectures.

Finally, integrating VSD with intervention and recovery
mechanisms offers a path toward closed-loop execution
monitoring.
Rather than treating an alarm as the endpoint,
future systems could use it to request a new viewpoint,
revise an action plan, invoke a recovery policy,
or seek human guidance.
Evaluating these systems through recovery success,
intervention cost, and end-to-end task completion
would connect detection quality to practical improvements
in robot autonomy and reliability.

% \clearpage

% ---------- Successful trajectories ----------
\begin{figure*}[t]
    \centering

    \begin{subfigure}{0.94\textwidth}
        \centering
        \includegraphics[width=\linewidth]{
            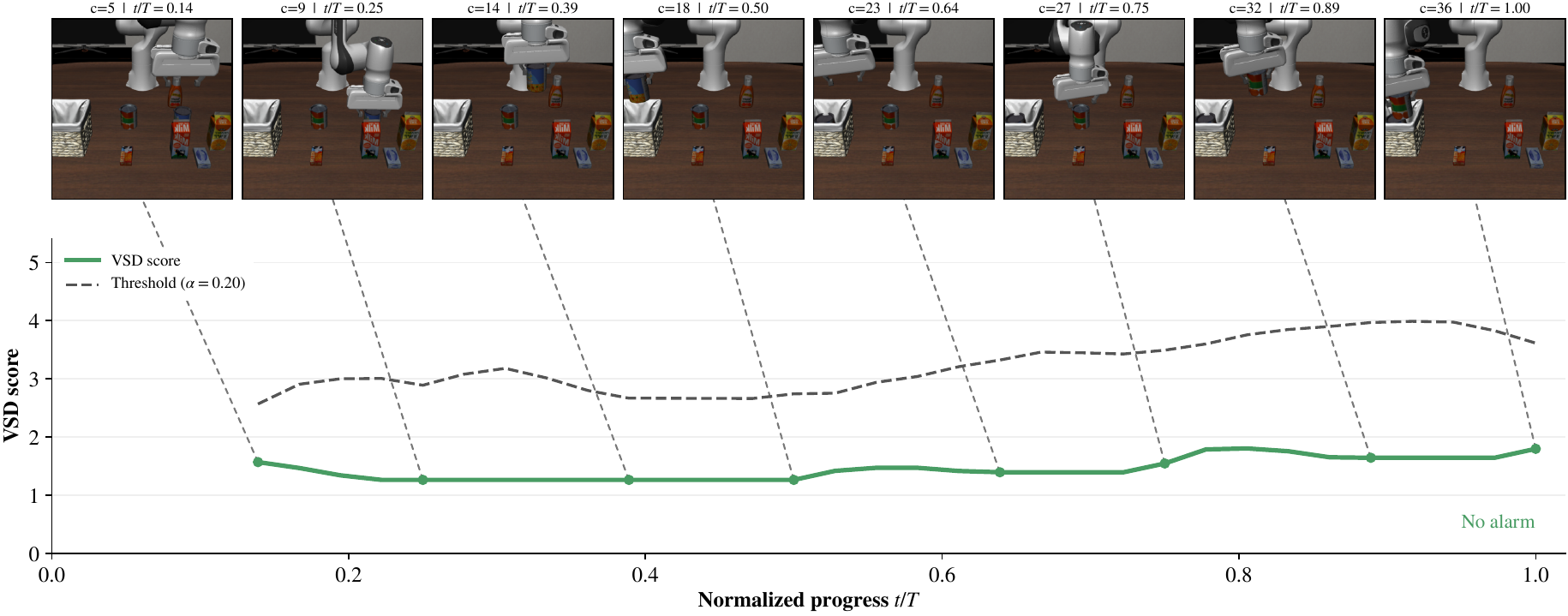
        }
        \caption{$\pi_0$.}
    \end{subfigure}

    \smallskip

    \begin{subfigure}{0.94\textwidth}
        \centering
        \includegraphics[width=\linewidth]{
            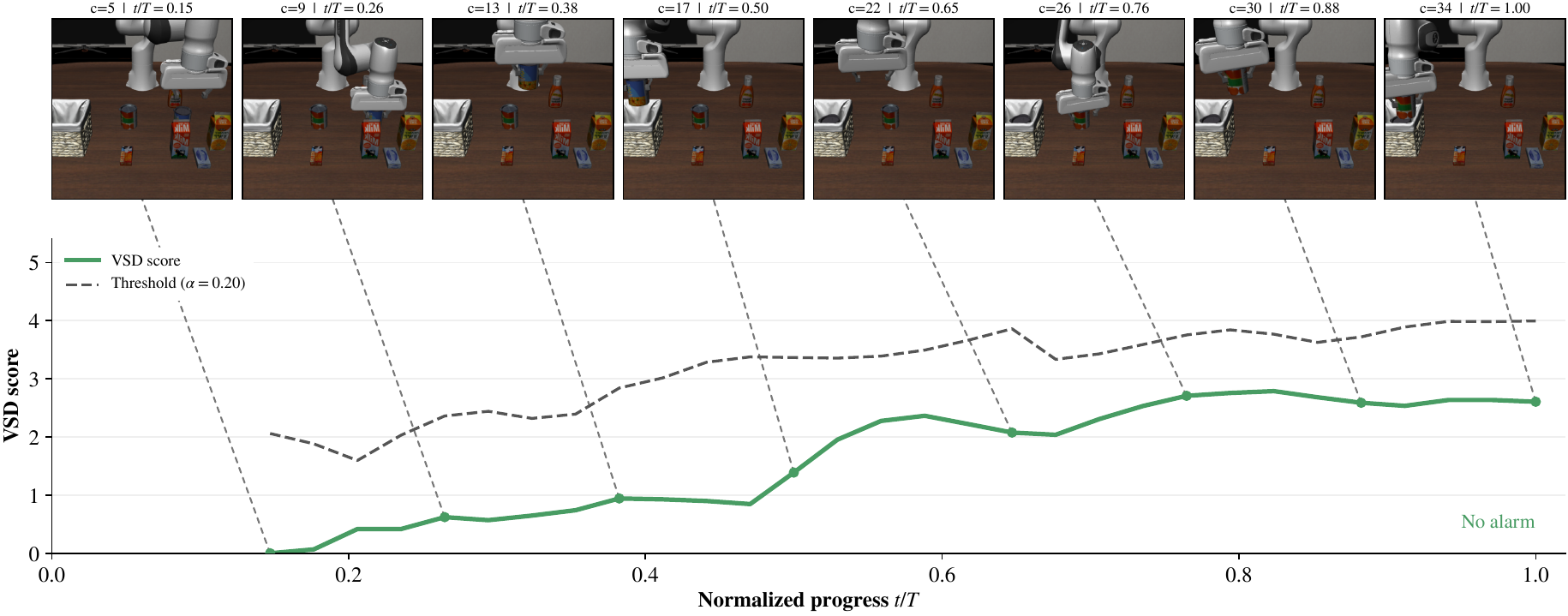
        }
        \caption{GR00T N1.7.}
    \end{subfigure}

    \smallskip

    \begin{subfigure}{0.94\textwidth}
        \centering
        \includegraphics[width=\linewidth]{
            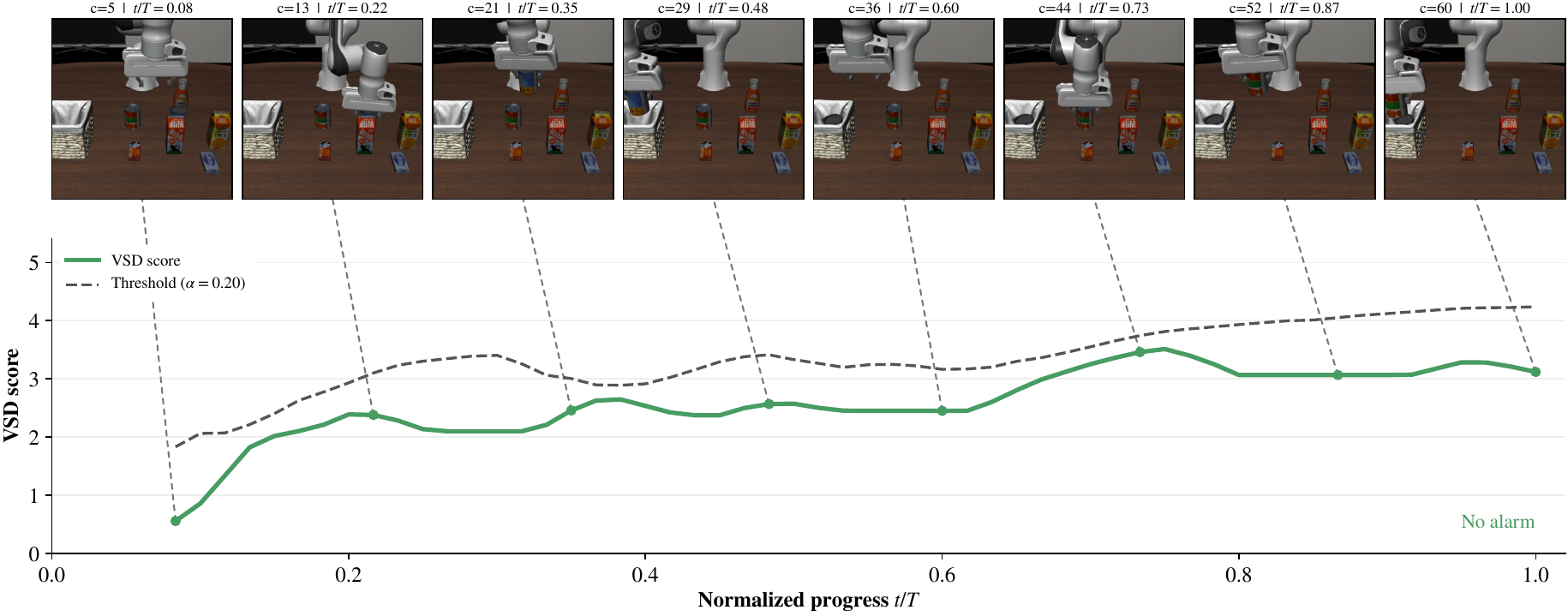
        }
        \caption{OpenVLA-OFT.}
    \end{subfigure}

    \caption{
        Successful LIBERO-10 trajectories without false alarms.
        All examples share the task of placing both the alphabet
        soup and the tomato sauce in the basket.
        Solid curves show VSD scores, and dashed curves show
        the time-dependent threshold at $\alpha=0.20$.
        Eight snapshots from simulation replays of the recorded
        actions are linked to the corresponding score samples.
        The horizontal axis denotes normalized chunk progress
        $t/T$, where $T$ is the full trajectory length.
    }
    \label{fig:successful_cases}
\end{figure*}

% ---------- Failed trajectories ----------
\begin{figure*}[t]
    \centering

    \begin{subfigure}{0.94\textwidth}
        \centering
        \includegraphics[width=\linewidth]{
            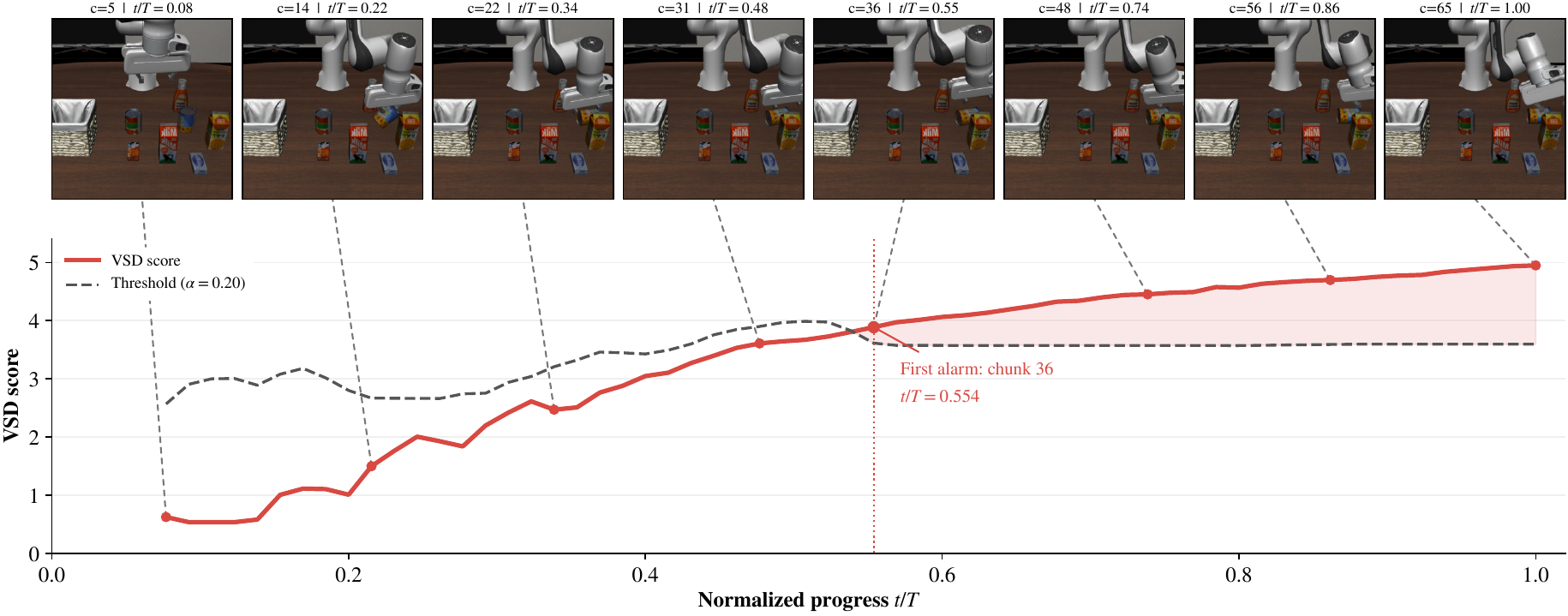
        }
        \caption{$\pi_0$: first alarm at chunk $36/65$
                 ($t/T=0.554$).}
    \end{subfigure}

    \smallskip

    \begin{subfigure}{0.94\textwidth}
        \centering
        \includegraphics[width=\linewidth]{
            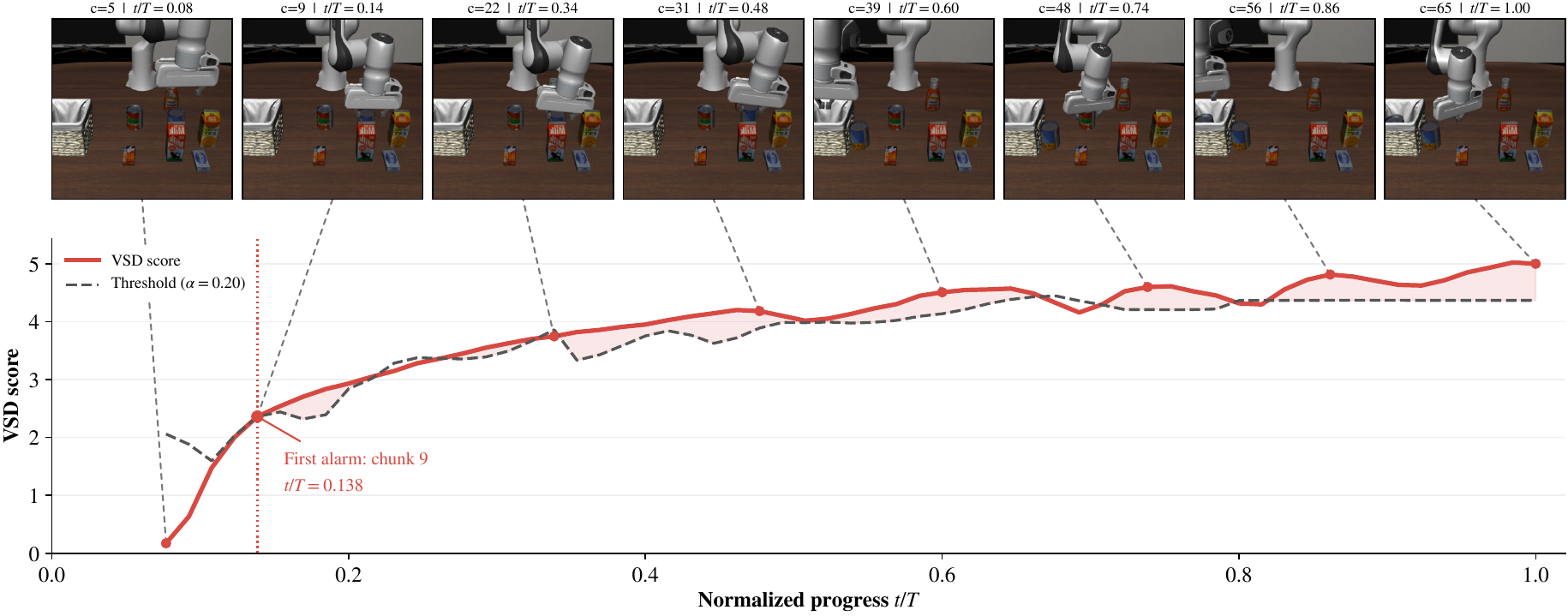
        }
        \caption{GR00T N1.7: first alarm at chunk $9/65$
                 ($t/T=0.138$).}
    \end{subfigure}

    \smallskip

    \begin{subfigure}{0.94\textwidth}
        \centering
        \includegraphics[width=\linewidth]{
            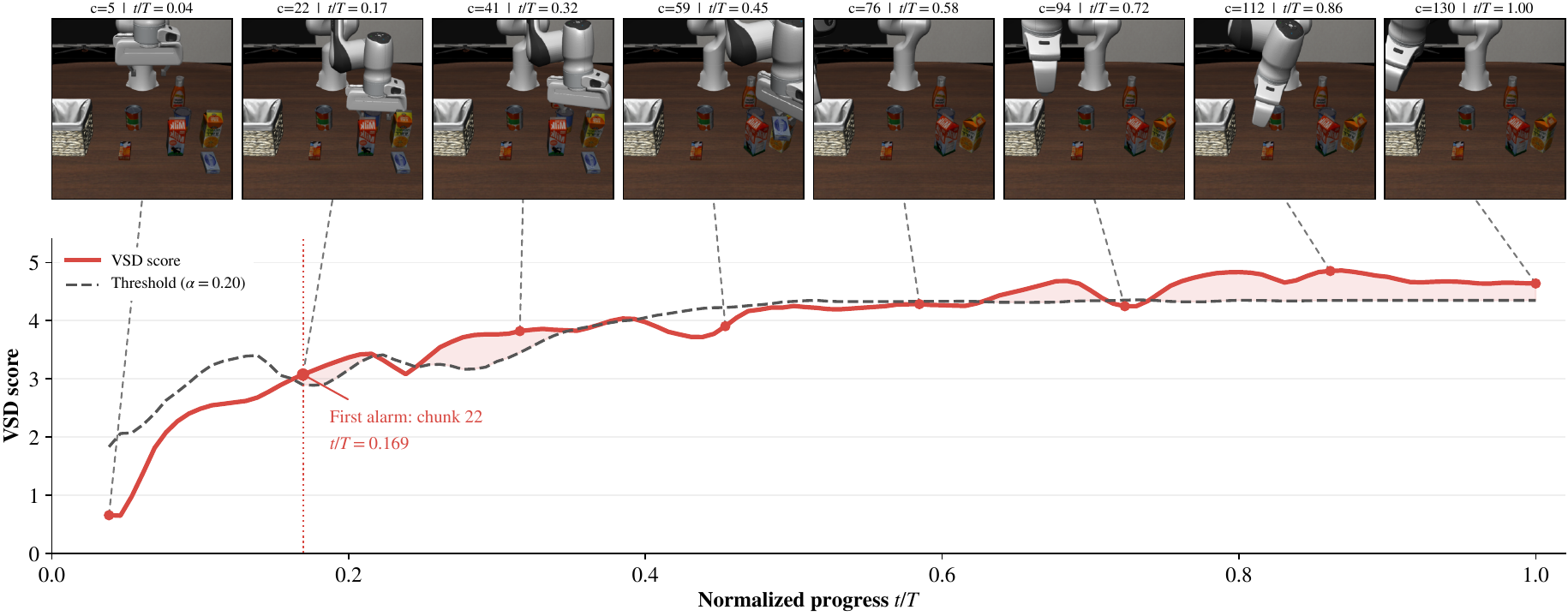
        }
        \caption{OpenVLA-OFT: first alarm at chunk $22/130$
                 ($t/T=0.169$).}
    \end{subfigure}

    \caption{
        Failed LIBERO-10 trajectories correctly detected by VSD,
        using the same task and visualization conventions as
        Figure~\ref{fig:successful_cases}.
        Red solid curves show VSD scores, and gray dashed
        curves show the time-dependent threshold at $\alpha=0.20$.
        Red vertical dotted lines mark the first alarms.
        Snapshots illustrate simulation replays of the
        recorded actions at the indicated chunks.
    }
    \label{fig:failed_cases}
\end{figure*}

\section{Visualizations}
\label{sec:visualizations}

\subsection{Distributions of Visual Projection}
\label{sec:visual_projection_distributions}

Figure~\ref{fig:vp_component_kde} visualizes the distributions
of visual-update magnitude, directional alignment, and their
combined Visual Projection (VP) signal.
We compare chunks from successful trajectories with chunks
at and after the first VSD alarm in failed trajectories.
This comparison examines how the underlying visual signals
behave during the detected portions of unsuccessful executions.

Across the three datasets, post-alarm failure chunks generally
exhibit lower visual-update magnitudes than successful chunks.
The alignment component provides a complementary view:
for GR00T N1.7, particularly on LIBERO-10 and VLA-Arena,
successful chunks concentrate at higher cosine similarities,
whereas post-alarm failure chunks extend toward lower values.
For $\pi_0$, the alignment distributions overlap more strongly,
especially on RoboTwin and VLA-Arena, while the magnitude
component exhibits a clearer shift between outcomes.
These differences indicate that the relative informativeness
of magnitude and alignment varies across policies and datasets.

VP combines visual-update magnitude with its alignment to the
overall update.
Its distributions consistently shift toward lower values
for post-alarm failure chunks, supporting the interpretation
that detected failures are associated with reduced
action-aligned visual signals.
 These plots highlight the visual-signal patterns associated with successful execution and detected failure states.

\subsection{Trajectory-Level Case Studies}
\label{sec:trajectory_case_studies}

Figures~\ref{fig:successful_cases} and~\ref{fig:failed_cases} present successful and failed LIBERO-10 test trajectories for $\pi_0$, GR00T, and OpenVLA-OFT on the task \textit{put both the alphabet soup and the tomato sauce in the basket}. This task requires the robot to manipulate two distinct objects and place both in the target basket, providing a multi-stage setting for examining how VSD behaves throughout execution. Each panel combines the VSD score, its time-dependent threshold at $\alpha=0.20$, and eight simulation snapshots obtained by replaying the recorded actions. Dashed connections associate the snapshots with their corresponding score samples, linking the detector's temporal response to the observed execution states.

Figure~\ref{fig:successful_cases} illustrates VSD's behavior during successful execution. For all three policies, the scores remain below their respective thresholds throughout the trajectories, producing no false alarms. These examples show that score variations during multi-stage manipulation can be accommodated without unnecessarily interrupting successful behavior. The paired snapshots and score curves make this behavior visible across the full execution, from the initial scene to task completion.

Figure~\ref{fig:failed_cases} illustrates how VSD identifies unsuccessful executions before the trajectories end. The first alarms occur at chunk $36/65$ for $\pi_0$, $9/65$ for GR00T, and $22/130$ for OpenVLA-OFT, corresponding to normalized progress $t/T=0.554$, $0.138$, and $0.169$, respectively. In the GR00T and OpenVLA-OFT examples, alarms arise within the first fifth of execution, while the $\pi_0$ example is detected slightly beyond the midpoint. These alarms provide opportunities for intervention before the remaining actions are executed. Together, the successful and failed examples demonstrate VSD's ability to preserve uninterrupted successful execution while providing timely warnings in unsuccessful trajectories across three policy architectures.

\end{document}